\documentclass[lettersize,journal]{IEEEtran}
\usepackage{amsmath,amsfonts}
\usepackage{algorithmic}
\usepackage{algorithm}
\usepackage{array}
\usepackage[caption=false,font=normalsize,labelfont=sf,textfont=sf]{subfig}
\usepackage{textcomp}
\usepackage{stfloats}
\usepackage{url}
\usepackage{verbatim}
\usepackage{graphicx}
\usepackage{cite}
\usepackage{xcolor,booktabs,colortbl,textcomp}
\definecolor{FedPDSRow}{RGB}{247,242,223}

\makeatletter
\@ifpackageloaded{amsmath}{}{\usepackage{amsmath}}
\@ifpackageloaded{amssymb}{}{\usepackage{amssymb}}
\@ifpackageloaded{graphicx}{}{\usepackage{graphicx}}
\@ifpackageloaded{booktabs}{}{\usepackage{booktabs}}
\@ifpackageloaded{algorithmic}{}{\usepackage{algorithmic}}
\makeatother

\begin{document}

\title{FedPDS: Dual-Path Personalized Federated Learning Under Dynamic Class-Proportion Shift}

\author{Junhao Xu, Zhengwei Ni,~\IEEEmembership{Member,~IEEE,}
Zhengguo Sheng,~\IEEEmembership{Senior Member,~IEEE,}
and Victor C. M. Leung,~\IEEEmembership{Life Fellow,~IEEE}%
\thanks{The work of Zhengwei Ni was supported in part by the Zhejiang Provincial
 Natural Science Foundation of China under Grant No.~LMS26F010017 and in part
by the Tongxiang General Artificial Intelligence Research Institute Project
TAGI2-B-2024-0017.}
\thanks{Junhao Xu is with Zhejiang Gongshang University, Hangzhou, China (e-mail: 1063587112@qq.com).}%
\thanks{Zhengwei Ni is with the School of Information and Electronic Engineering
(Sussex Artificial Intelligence Institute), Zhejiang Gongshang University,
Hangzhou 310018, China (e-mail: zhengwei.ni@zjgsu.edu.cn).}%
\thanks{Zhengguo Sheng is with the Sussex Artificial Intelligent Institute,
Zhejiang Gongshang University, Hangzhou 310018, China, and also with the
Department of Engineering and Design, University of Sussex, BN1 9RH, Brighton,
U.K. (e-mail: z.sheng@sussex.ac.uk).}%
\thanks{Victor C. M. Leung is with the Artificial Intelligence Research Institute,
Shenzhen MSU-BIT University, Shenzhen 518172, China, also with the College of
Computer Science and Software Engineering, Shenzhen University, Shenzhen
518060, China, and also with the Department of Electrical and Computer
Engineering, The University of British Columbia, Vancouver, BC V6T 1Z4,
Canada (e-mail: vleung@ieee.org).}%
\thanks{Zhengwei Ni is the corresponding author.}}

\maketitle

\begin{abstract}
In personalized federated learning with intermittent client participation, dynamic class-proportion shift affects current predictions and changes class contributions to shared backbone gradients. We propose FedPDS (Federated Proportion-Guided Dual-Path Supervision) for federated classification with changing class proportions and approximately stable class-conditional distributions. Built on a shared backbone and private classification heads, FedPDS combines shared semantic prototype construction with local class-frequency-guided semantic transfer. Progressive federated prototype geometric debiasing (P-FGD) constructs shared semantic prototypes through fast–slow prototype fusion, progressive correction along the common mean direction, and reliability control. Fisher–Hellinger Semantic Transfer (FHST) combines smoothed class frequencies from the current round with these prototypes to construct teacher distributions over non-target classes. It supervises private heads by minimizing a weighted sum of squared differences between the square roots of teacher and student probabilities. The shared backbone receives prototype-based discriminative supervision, with an additional margin regulated by the currently measured class-frequency change and self-normalized feature residuals. The two paths share semantic prototypes, with additional gradients applied separately to the backbone and private heads. Cross entropy jointly trains both components. We evaluate personalized accuracy over predefined round windows under four controlled class-proportion drift scenarios on CIFAR-10, CINIC-10, and UCI Human Activity Recognition (HAR). The results support the effectiveness of FedPDS across the evaluated datasets and controlled drift scenarios.
\end{abstract}


\section{Introduction}
\label{sec:introduction}

\IEEEPARstart{I}{nternet} of Things (IoT) devices and edge intelligence applications increasingly require classification models to operate continuously across distributed devices and edge nodes. The class composition observed at each node can change with user behavior, device usage, and environmental conditions. Federated learning enables distributed modeling by aggregating local client updates while keeping raw data on individual devices \cite{ref1}. In evolving data streams, statistical heterogeneity includes both differences in class distributions across clients and temporal changes within individual clients. Personalized federated learning must therefore accommodate local prediction requirements while coordinating adaptation to current class proportions with stable shared representation learning.

This work focuses on dynamic class-proportion shift, where the class distribution \(P_i^t(y)\) of client \(i\) changes across communication rounds \(t\), while \(P_i^t(x\mid y)\) remains approximately stable \cite{ref2}. This setting isolates the effects of changing class proportions on personalized federated classification. It also distinguishes the studied problem from broader concept drift involving changes in class-conditional distributions. We investigate this setting using controlled drift protocols, without assuming that it captures every type of distribution change in real-world IoT data streams.

Existing federated learning methods address statistical heterogeneity and temporal changes from several perspectives. FedProx \cite{ref3} and SCAFFOLD \cite{ref4} address optimization discrepancies under heterogeneous data. FedRep \cite{ref5} and FedPAC \cite{ref6} separate shared representations from local classifiers. Flash \cite{ref7} and FedDrift \cite{ref8} adapt optimization or maintain multiple models to accommodate changing distributions. Under dynamic class-proportion shift, changing class proportions affect current classification decisions and alter the contributions of individual classes to shared-backbone gradients. Coordinating decision adaptation with shared representation learning is therefore the central problem considered here. To examine these effects, we conduct paired diagnostic experiments under controlled drift using the CIFAR-10 validation split. We observe prediction mismatch following synchronized abrupt changes in class proportions and changes in backbone cross-entropy gradient mixtures under linear drift (Appendix~A.6, Fig.~A2). These observations indicate that class-proportion shift affects both current predictions and the classification training signals received by the backbone in the studied settings.

Motivated by these observations, we propose FedPDS (Federated Proportion-Guided Dual-Path Supervision), a personalized federated learning method for dynamic class-proportion shift. FedPDS combines current local class proportions with shared semantic prototypes to guide private-head adaptation and uses the same prototypes to guide discriminative representation learning in the shared backbone. Under partial client participation, the classes observed and their coverage can vary across rounds, affecting the direction and reliability of the aggregated prototypes. To address this variability, we introduce progressive federated prototype geometric debiasing (P-FGD). P-FGD constructs shared semantic prototypes through fast and slow prototype fusion and progressive geometric correction. It assigns each class prototype a reliability weight based on class coverage, cross-client directional consistency, and temporal stability. Both supervision paths use the resulting prototypes and their reliability weights.

Using these prototypes, the classification-head path performs Fisher--Hellinger Semantic Transfer (FHST). FHST combines smoothed class frequencies from the current round with prototype similarities to construct FHST teacher distributions over non-target classes. It transfers relations among these classes through weighted squared differences between square-root probabilities. Detaching the input features confines this additional supervision to the private classification head. The backbone path uses the same prototypes for discriminative supervision weighted by prototype reliability and class rarity. Its additional margin depends on the currently measured class-frequency change, prediction correctness of the global-backbone prototype teacher, and self-normalized feature residuals. Thus, P-FGD provides the shared semantic reference, FHST guides private-head adaptation using current class frequencies, and prototype-based discriminative supervision supports backbone learning.

The main contributions of this work are summarized as follows.

\begin{enumerate}

\item \textbf{Local class-frequency-guided semantic transfer for private classification heads.}
We introduce FHST, which combines smoothed class frequencies from the current round with shared semantic prototype similarities to construct FHST teacher distributions. FHST performs square-root probability matching over non-target classes using FHST non-target matching weights, with additional gradients confined to the private classification head.

\item \textbf{Reliable, debiased shared semantic prototypes for dual-path supervision.}
We introduce P-FGD, which combines fast--slow prototype fusion, geometric correction, and class reliability control. The resulting prototypes provide a common semantic reference for FHST and backbone discriminative supervision. FedPDS directs additional supervision to the head and backbone separately, while base cross-entropy continues to optimize both components jointly.

\item \textbf{Diagnostic analysis and evaluation under dynamic class-proportion shift.}
Controlled paired diagnostics reveal prediction mismatch after abrupt changes in class proportions and changes in backbone class-gradient mixtures under linear drift. We evaluate FedPDS under four controlled drift scenarios on CIFAR-10, CINIC-10, and UCI HAR. Static experiments, component ablations, heterogeneous client settings, and communication payload analysis further examine its applicability and associated costs.

The source code of our proposed FedPDS is available at https://github.com/dream001871-cell/FedPDS.
\end{enumerate}

\section{Related Work}
\label{sec:related_work}

\subsection{Static Data Heterogeneity and Federated Optimization}
\label{subsec:static_heterogeneity}

Statistical heterogeneity across clients is a fundamental challenge in federated optimization. FedAvg learns a shared model through local training and server-side parameter aggregation, but heterogeneous client distributions can produce inconsistent local update directions. FedProx introduces a proximal term to constrain deviations from the global model, whereas SCAFFOLD uses control variates to correct local update bias. These methods primarily address heterogeneity through optimization.

Class-distribution skew is another important source of statistical heterogeneity. FedLC \cite{ref10} calibrates classification logits using local class distributions. FedNH \cite{ref11} combines class-prototype uniformity and semantics to address class imbalance, while FedDisco \cite{ref12} adjusts aggregation weights according to discrepancies between local and global class distributions. These approaches address distribution differences through calibration, prototype construction, and aggregation. Our setting additionally involves temporal changes in class proportions and intermittent client participation. We therefore investigate how current class frequencies and changes measured between successive client participations can guide continued personalized training.

\subsection{Personalized Federated Learning With Parameter Decoupling}
\label{subsec:parameter_decoupling}

Personalized federated learning retains client-specific parameters to accommodate differences between a shared model and local prediction requirements. Ditto \cite{ref13} optimizes regularized local models alongside a global model. FedRep learns shared representations with private classification heads, while Fed-RoD \cite{ref14} separates generic and personalized predictors. FedPAC combines feature alignment with classifier collaboration, and pFedFDA \cite{ref15} adapts global generative classifiers to local feature distributions. These methods provide complementary approaches to parameter-level and distribution-level personalization.

FedBSD \cite{ref16} employs backbone self-distillation in its federated learning framework. To address dynamic shifts in class proportions, FedPDS augments local feature distillation with two supervision paths. One adapts the private classification heads to the current local distributions, while the other guides the shared backbone to learn discriminative representations. P-FGD constructs reliable, geometrically debiased semantic prototypes that serve as a common reference for both paths. In the head path, FHST combines prototype similarities with current local class proportions to construct a teacher that transfers relations among non-target classes to the private heads. The backbone path uses the same prototypes to provide discriminative supervision.

\subsection{Federated Learning Under Temporal Distribution Shift}
\label{subsec:temporal_distribution_shift}

Dynamic federated learning studies model adaptation when client data distributions evolve over time. Flash detects drift through the magnitude of parameter updates required for local adaptation and adjusts client training and server optimization. FedDrift maintains multiple models to accommodate concept changes occurring at different times across clients. FedCCFA \cite{ref17} combines class-level classifier clustering with feature-anchor-based alignment to address distributed concept drift.

Prototype-based approaches also address temporal changes. FedMLP \cite{ref18} combines prototype-based, semantic-prototype-based, and inter-task regularization to address classifier shift and forgetting under dynamic heterogeneity. FedPLC \cite{ref19} integrates prototype-anchored representation learning with label-wise adaptation of classifier communities under concept drift.

These methods investigate drift-aware optimization, model maintenance, classifier clustering, and semantic preservation under different settings. We focus specifically on changing class proportions with approximately stable class-conditional distributions. Under this assumption, changing class composition can still affect classification decisions and the relative contributions of individual classes to backbone optimization.

\subsection{Federated Prototypes and Knowledge Distillation}
\label{subsec:prototypes_distillation}

Class prototypes support class-level semantic exchange across clients. FedProto \cite{ref20} aggregates local feature prototypes and uses global prototypes to regularize representations. FedPAC and pFedFDA also exploit global class-level or feature-distribution information for personalized prediction. Under partial participation and changing class coverage, prototype direction, observation coverage, and temporal stability require separate consideration. P-FGD combines fast--slow prototype fusion, geometric correction, and reliability control to provide shared prototypes and prototype reliability weights for both supervision paths.

Knowledge distillation provides another means of preserving shared knowledge during federated training. FedNTD \cite{ref21} excludes the ground-truth class from the distillation distribution to reduce forgetting of global knowledge. Decoupled Knowledge Distillation \cite{ref22} separates target-class knowledge from relations among non-target classes. FHST follows the established principle of supervising the ground-truth class through cross-entropy while transferring relations among non-target classes. It constructs FHST teacher distributions using current smoothed class frequencies and shared semantic prototypes, then performs semantic transfer through weighted squared differences between square-root probabilities.

\section{Problem Formulation and Motivation}
\label{sec:problem_motivation}

\subsection{Federated Learning Setting}
\label{subsec:federated_setting}

Consider a federated classification system with \(N\) clients. At communication round \(t\), the participating client set is denoted by \(\mathcal{S}_t\). Each participating client \(i\) obtains training samples from its time-varying local distribution \(P_i^t(x,y)\) and performs local updates. The server aggregates the shared parameters uploaded by participating clients, while private parameters remain on individual clients.

The model of client \(i\) consists of a shared backbone \(f_{\theta}\) and a private classification head \(h_{\phi_i}\). Its prediction takes the form
\begin{equation}
h_{\phi_i^t}\bigl(f_{\theta^t}(x)\bigr).
\label{eq:personalized_prediction}
\end{equation}
The backbone parameters \(\theta\) are shared across clients and aggregated by the server, whereas \(\phi_i\) remains private to client \(i\).

Our objective is to improve personalized prediction under changing class proportions and partial client participation. Specifically, we investigate how current smoothed class frequencies, measured class-frequency changes, and shared semantic prototypes can guide adaptive updates to private heads and the shared backbone.

\subsection{Dynamic Class-Proportion Shift}
\label{subsec:class_proportion_shift}

We focus on dynamic class-proportion shift. The local joint distribution is factorized as
\begin{equation}
P_i^t(x,y)
=
P_i^t(x\mid y)\,\pi_i^t(y),
\label{eq:joint_distribution}
\end{equation}
where \(\pi_i^t(y)=P_i^t(y)\) denotes the class-proportion distribution of client \(i\) at round \(t\). It describes class occurrence probabilities before conditioning on a particular input. For a given input \(x\), \(P_i^t(y\mid x)\) denotes the input-conditioned class probabilities.

In the controlled data-generation process, the class-conditional distribution remains approximately unchanged:
\begin{equation}
P_i^t(x\mid y)
\approx
P_i^{t+1}(x\mid y),
\label{eq:class_conditional_stability}
\end{equation}
while \(\pi_i^t(y)\) varies across rounds. This setting corresponds to label shift, where class proportions change while class-conditional distributions remain relatively stable. Through Bayes' rule, changing class proportions can still alter \(P_i^t(y\mid x)\), even when \(P_i(x\mid y)\) remains unchanged. We therefore distinguish this setting from more general concept drift according to whether the class-conditional distribution changes. A change in input-conditioned class probabilities alone does not establish that the class-conditional distribution has changed.

We adopt an online training protocol in which clients continue to update their local models as local class proportions change over time. Thus, the parameter updates at round \(t\) depend on the current data distribution, previous model states, and which clients participate in that round. In IoT systems, gradual changes in device usage, abrupt task switches, and recurring operating cycles can alter the relative frequencies of data classes. These shifts may occur at different times when clients follow separate schedules, or simultaneously in response to a common event. We therefore consider four controlled scenarios to evaluate adaptation under different temporal patterns and degrees of synchronization across clients.

Linear drift models gradual changes in class proportions and tests whether the model can track an evolving local distribution. Staggered abrupt drift introduces sudden changes at different times across clients and evaluates learning when pre-shift and post-shift distributions coexist. Periodic drift models recurring changes in class proportions and tests whether the model continues to adapt as earlier distributions recur. Synchronized abrupt drift introduces a sudden change in class proportions at all clients in the same round and evaluates adaptation to a system-wide shift. In all four scenarios, we vary class-sampling probabilities across rounds while keeping the class-conditional candidate sample pools fixed to isolate the effect of dynamic class-proportion shift. Section~\ref{sec:experiments} details the experimental setup.

\subsection{Motivating Experimental Observations}
\label{subsec:motivating_observations}

We conduct paired diagnostic experiments to examine how dynamic class-proportion shift affects different parameter components of a personalized federated model. Negative log-likelihood (NLL) measures prediction error through the negative log-probabilities assigned to ground-truth labels, with lower values indicating better predictions under this criterion. With model parameters and class-conditional probe samples fixed, reweighting NLL according to the changed class proportions increases the evaluation loss. Diagnostic correction using current class frequencies reduces this loss, whereas a class-misaligned frequency-ratio correction does not. This observation indicates that predictions from a historical classifier can become mismatched to the current class composition, even when class-conditional distributions remain approximately stable.

Changing class proportions also affect the classification optimization signals received by the shared backbone. Under linear drift, backbone cross-entropy gradient mixtures weighted by initial and current class proportions progressively diverge. Gradients estimated from current training samples align more closely with the mixture weighted by current proportions. These observations indicate that changing class proportions reweight class contributions to shared representation learning. Thus, even when \(P(x\mid y)\) remains stable, the backbone's optimization direction can change over time. Together, the diagnostics reveal prediction mismatch and changes in class contributions to backbone classification gradients. Experimental details, results, and the gradient decomposition are provided in Sections~A.6 and~A.7 of the Appendix.


\section{Method}
\label{sec:method}

\subsection{Overall Framework}
\label{subsec:framework}

\begin{figure*}[!t]
    \centering
    \includegraphics[width=\textwidth]{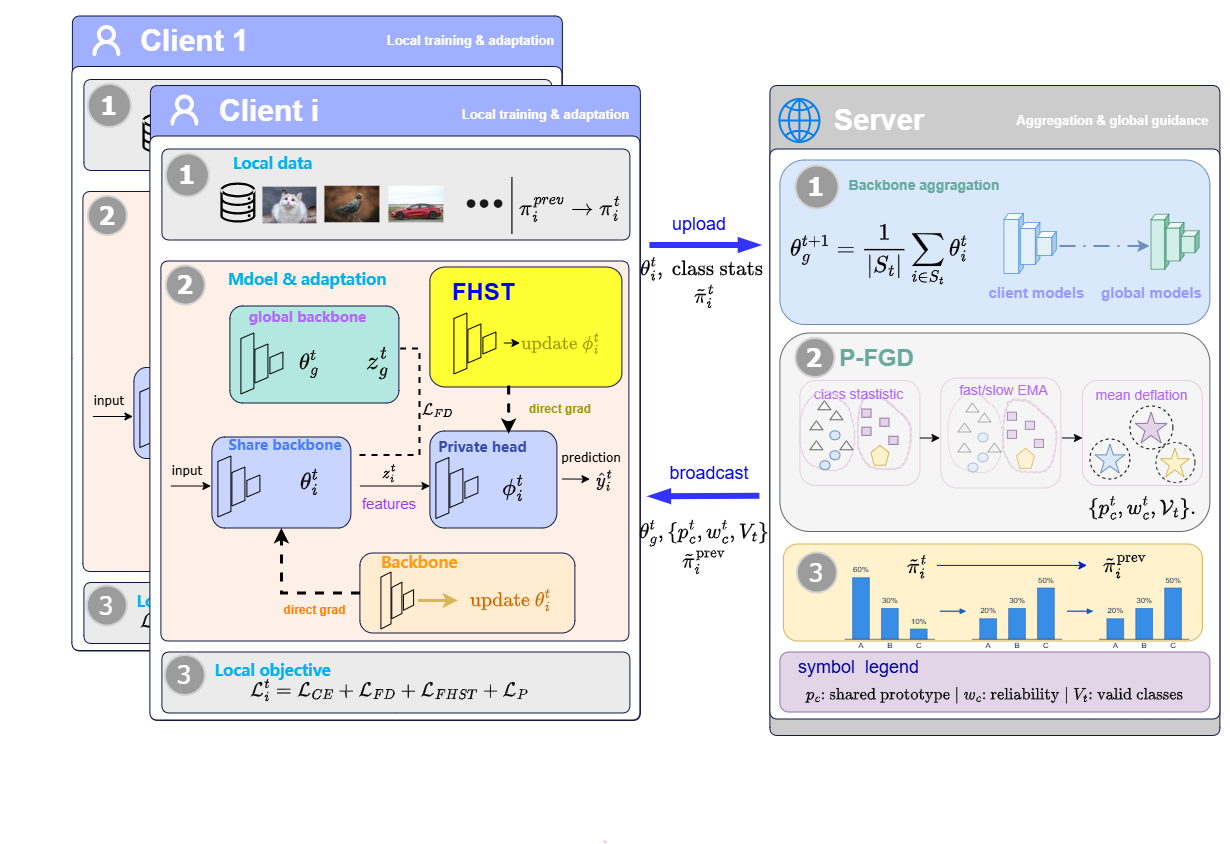}
    \caption{Overview of FedPDS. The server maintains shared semantic prototypes and prototype reliability weights through P-FGD. Clients use these prototypes for private-head FHST and backbone prototype supervision. Solid arrows indicate data or semantic guidance, while dashed arrows marked ``direct grad'' indicate the direct gradient flow of additional supervision. The class-frequency update at the server replaces each participating client's previous frequency record with its current record. Updated prototypes are used from the next round. Loss coefficients are omitted in the schematic; the full objective is given in~\eqref{eq:joint_objective}.}
    \label{fig:fedpds_framework}
\end{figure*}

As shown in Fig.~\ref{fig:fedpds_framework}, FedPDS uses a shared backbone and private classification heads. The server aggregates the backbone parameters of participating clients, while each client retains its own classification head for personalized prediction. FedPDS augments cross-entropy and feature distillation with two core designs. First, the server uses P-FGD to construct debiased shared semantic prototypes and assign a reliability weight to each class prototype. Second, FHST combines prototype similarities with smoothed class frequencies estimated from each client's current-round training data to construct a teacher that transfers relations among non-target classes to the private head. The backbone path uses the same prototypes to guide discriminative representation learning and adjusts an additional margin based on the detected change in class proportions and the representation residual. Both paths use the same prototypes and reliability weights. Their auxiliary losses directly update the private classification head and the shared backbone, respectively.

At the beginning of round \(t\), the server broadcasts the global backbone parameters \(\theta_g^t\), shared semantic prototypes \(p_c^t\), prototype-reliability weights \(w_c^t\), and valid-class set \(\mathcal V_t\). It also sends each participating client its smoothed class-frequency records from the prior participation, denoted as \(\tilde{\pi}_i^{\mathrm{prev}}\). Each client initializes its local backbone with \(\theta_g^t\), retains its private head, and computes current smoothed class frequencies \(\tilde{\pi}_i^t\) from training labels. The difference between the current and previous frequency records determines the current drift signal. Successive client participations need not occur in consecutive communication rounds.

Clients construct separate additional supervision for the private head and shared backbone. FHST matches square-root probabilities over non-target classes using FHST non-target matching weights. By detaching input features, this extra supervision signal only updates the private classification head. The backbone path uses a prototype discriminative loss weighted by prototype reliability and class rarity. Its additional margin depends on the currently detected frequency change, global-backbone prototype teacher correctness, and self-normalized feature residuals. Base cross-entropy jointly updates the backbone and head, while feature distillation aligns local features with a frozen global backbone teacher.

At the end of the round, clients upload their backbone parameters, class-wise feature sums and sample counts, and current smoothed class frequencies. Private classification heads remain local. The server aggregates backbone parameters and updates shared prototypes through fast--slow prototype fusion and geometric correction. It computes prototype reliability weights using class coverage, cross-client directional agreement, and temporal stability. The resulting prototypes and weights become available in round \(t+1\). Each participating client's current frequency record replaces its previous record; records of nonparticipating clients remain unchanged. Historical drift pressure is not accumulated, and prototypes formed at the round's end are not reused in that round's local updates.

\subsection{Base Model: PFAKD Feature Alignment and Distillation}
\label{subsec:base_model}

Following PFAKD~\cite{ref9}, FedPDS uses a shared backbone with a private classification head for each client. The server aggregates the backbone parameters of participating clients, while each client retains its own classification head for local prediction. During local training, the cross-entropy loss updates both the local backbone and the private classification head. Feature distillation uses the frozen global backbone as a teacher to align local features with the corresponding global features.

 At the beginning of round \(t\), client \(i\) replaces its local backbone with \(\theta_g^t\) while retaining its private head \(\phi_i^t\). The local and frozen global backbones produce \(z_i^t(x)=f(x;\theta_i^t)\) and \(z_g^t(x)=f(x;\theta_g^t)\), respectively. Base supervision \(\mathcal L_{\mathrm{CE}}\) is the standard cross-entropy between the private head's prediction and ground-truth label \(y\). Feature distillation additionally aligns the local representation with the frozen global backbone teacher:
\begin{equation}
\mathcal L_{\mathrm{FD}}
=\frac{1}{d}\left\|z_i^t(x)-\operatorname{sg}(z_g^t(x))\right\|_2^2,
\label{eq:feature_distillation}
\end{equation}
where \(d\) is the feature dimension and \(\operatorname{sg}(\cdot)\) denotes stop-gradient. This base architecture supports personalized prediction and shared representation learning. Feature distillation itself does not explicitly use class frequencies or their changes. FedPDS introduces additional supervision for the head and backbone on top of this architecture.

\subsection{P-FGD: Reliable, Debiased Shared Semantic Prototypes}
\label{subsec:pfgd}

P-FGD constructs a common set of shared semantic prototypes for both supervision paths. Under partial client participation and time-varying class coverage, observed classes may exhibit inconsistent sample availability and prototype direction alignment. P-FGD handles temporal updates, geometric correction, and supervision reliability through separate operations.

During the final local epoch of round \(t\), client \(i\) accumulates class-wise feature sums \(\mathbf f_{i,c}^t\) and sample counts \(n_{i,c}^t\). Features are computed before each minibatch update, detached, and normalized individually before accumulation. These statistics are uploaded after local training. Precise definitions are provided in Appendix~\ref{app:prototype_stats}. The server aggregates participating clients' statistics to obtain the observed class direction:
\begin{equation}
\bar p_c^t=\operatorname{norm}\!\left(
\frac{\sum_{i\in\mathcal S_t}\mathbf f_{i,c}^t}
{\sum_{i\in\mathcal S_t}n_{i,c}^t}
\right),
\label{eq:observed_prototype}
\end{equation}
where \(\operatorname{norm}(v)=v/\|v\|_2\), with safe handling of zero norms in implementation. The operator \(\operatorname{clip}(u,l,r)=\min(r,\max(l,u))\) truncates \(u\) to \([l,r]\), and \(\mathbf 1[A]\) equals one if condition \(A\) holds and zero otherwise. Let \(\mathcal O_t\) denote classes with positive sample counts in round \(t\), and \(\mathcal V_t\) denote classes with valid historical prototypes at the round's beginning. The valid set becomes \(\mathcal V_{t+1}=\mathcal V_t\cup\mathcal O_t\). Only currently observed classes update their fast and slow prototypes. Newly observed classes are initialized with their current directions, while unobserved historical classes retain their previous directions.

For previously observed classes that reappear, the server updates fast and slow prototypes using an exponential moving average (EMA) for each:
\begin{equation}
p_{c,F}^{t+1}=\operatorname{norm}\!\left(
\mu_F p_{c,F}^{t}+(1-\mu_F)\bar p_c^t
\right),
\label{eq:fast_prototype}
\end{equation}
\begin{equation}
p_{c,S}^{t+1}
=\operatorname{norm}\!\bigl(
\mu_S p_{c,S}^{t}+(1-\mu_S)\bar p_c^t
\bigr),
\quad \mu_S>\mu_F.
\label{eq:slow_prototype}
\end{equation}
Here, \(\mu_F\) and \(\mu_S\) are the fast and slow prototype EMA coefficients. The larger slow prototype EMA coefficient gives greater weight to historical states and provides stronger temporal smoothing. Their directional discrepancy is \(d_c^{t+1}=1-\cos(p_{c,F}^{t+1},p_{c,S}^{t+1})\). It determines the fast-state mixing weight \(\lambda_c^{t+1}=\operatorname{clip}(d_c^{t+1}/\tau_{\mathrm{tr}},0,1)\), yielding
\begin{equation}
p_{c,M}^{t+1}=\operatorname{norm}\!\bigl(
\lambda_c^{t+1}p_{c,F}^{t+1}
+(1-\lambda_c^{t+1})p_{c,S}^{t+1}
\bigr).
\label{eq:prototype_fusion}
\end{equation}
The scale \(\tau_{\mathrm{tr}}\) controls how quickly the fast-state weight increases with directional discrepancy. Larger discrepancies favor the fast prototype, whereas closer agreement favors the temporally smoother slow prototype.

When at least two valid classes are available, P-FGD computes the mean fused direction \(b^{t+1}=|\mathcal V_{t+1}|^{-1}\sum_{c\in\mathcal V_{t+1}}p_{c,M}^{t+1}\). It then obtains the centered residual direction \(\hat p_{c,R}^{t+1}=\operatorname{norm}(p_{c,M}^{t+1}-b^{t+1})\). The final prototype progressively combines the original and debiased directions:
\begin{equation}
p_c^{t+1}=\operatorname{norm}\!\bigl(
(1-\alpha_{t+1})p_{c,M}^{t+1}
+\alpha_{t+1}\hat p_{c,R}^{t+1}
\bigr),
\label{eq:geometric_correction}
\end{equation}
\begin{equation}
\alpha_{t+1}
=\alpha_{\max}
\min\!\left(1,\max\!\left(0,\frac{t-1}{T_w-1}\right)\right),
\quad T_w>1.
\label{eq:correction_schedule}
\end{equation}
Here, \(\alpha_{\max}\) limits the contribution of the debiased direction, and \(T_w\) is the geometric-correction warm-up duration. A near-zero centered residual triggers a fallback to the original direction. Geometric correction is skipped when fewer than two valid classes are available. Progressive mixing avoids applying the full correction immediately during early training.

Prototype reliability is determined by class coverage \(q_{c,\mathrm{cov}}^{t+1}\), cross-client directional agreement \(q_{c,\mathrm{agr}}^{t+1}\), and temporal stability \(q_{c,\mathrm{tmp}}^{t+1}\). Their definitions, including directional dispersion \(D_c^t\), are provided in Appendix~\ref{app:prototype_stats}. For currently observed classes,
\begin{equation}
w_c^{t+1}=\left(
q_{c,\mathrm{cov}}^{t+1}
q_{c,\mathrm{agr}}^{t+1}
q_{c,\mathrm{tmp}}^{t+1}
\right)^{\rho}.
\label{eq:prototype_reliability}
\end{equation}
The prototype reliability exponent \(\rho>0\) controls the mapping from the product of the three components to reliability, with \(w_c^{t+1}\in[0,1]\). Unobserved historical classes retain their prototypes but receive zero reliability for the next round. These weights determine non-target matching contributions in FHST and modulate sample weights and margin strength in backbone supervision.

\subsection{FHST: Local Class-Frequency-Guided Semantic Transfer}
\label{subsec:fhst}

FHST facilitates private-head adaptation by combining current smoothed class frequencies with round-start prototypes. It leverages prototype-reliability scores to derive matching weights for modeling relationships among non-target classes. Its input features are detached so that the additional supervision directly updates only the private head.

Before local training, client \(i\) counts class occurrences \(n_{i,c}^t\) in the current training view, with \(n_i^t=\sum_{k=1}^{C}n_{i,k}^t\) and \(C\) classes. All local epochs use this same training view, and the final incomplete minibatch is retained. Additive smoothing yields the current smoothed class frequencies:
\begin{equation}
\tilde{\pi}_{i,c}^t
=\frac{n_{i,c}^t+a}{n_i^t+Ca},
\qquad a=1.
\label{eq:smoothed_frequency}
\end{equation}
Here, \(a\) is the additive smoothing parameter. These smoothed class frequencies are used for FHST teacher construction, frequency-change measurement, and rarity weighting. Previous-participation frequency records use the same definition. For numerical stability in teacher-logit logarithms, frequencies are additionally floored and renormalized:
\begin{equation}
\tilde{\pi}_{i,c}^{t,\mathrm{clip}}
=\frac{\max(\tilde{\pi}_{i,c}^t,\varepsilon_{\pi})}
{\sum_{k=1}^{C}\max(\tilde{\pi}_{i,k}^t,\varepsilon_{\pi})},
\quad \varepsilon_{\pi}=10^{-6}.
\label{eq:clipped_frequency}
\end{equation}
For local feature \(z_i^t(x)\) and valid class \(c\in\mathcal V_t\), the FHST teacher logit is
\begin{equation}
\ell_{i,c}^{T,t}(x)
=\frac{\cos\!\bigl(
\operatorname{sg}(z_i^t(x)),\operatorname{sg}(p_c^t)
\bigr)}{\tau_p}
+\log\tilde{\pi}_{i,c}^{t,\mathrm{clip}}.
\label{eq:teacher_logits}
\end{equation}
The prototype temperature \(\tau_p>0\) controls the scale of semantic similarity relative to the log-frequency term. The similarity term provides sample-level semantic information, while the frequency term conditions the FHST teacher on the client's current class composition. Student logits are
\begin{equation}
\ell_i^{S,t}(x)
=h_i\!\left(\operatorname{sg}(z_i^t(x));\phi_i^t\right).
\label{eq:student_logits}
\end{equation}
Here, \(h_i(\cdot;\phi_i^t)=h_{\phi_i^t}(\cdot)\) denotes client \(i\)'s private classification head, and \(p_c^t\) is available before round \(t\) begins. Detaching the local input features prevents FHST from directly updating the backbone.

For ground-truth label \(y\), define \(\mathcal N_t(y)=\mathcal V_t\setminus\{y\}\). Samples are eligible only when \(|\mathcal N_t(y)|\ge2\). Teacher and student logits are divided by temperature \(\tau_h\), then separately normalized by softmax over the same set \(\mathcal N_t(y)\). This produces teacher and student distributions \(P_i^{T,t}(x)\) and \(P_i^{S,t}(x)\), respectively. Class-wise definitions are provided in Appendix~\ref{app:fhst_normalization}. Cross-entropy retains responsibility for ground-truth supervision, while FHST transfers relative relations among non-target classes.

FHST non-target matching weights are normalized from prototype reliability weights \(w_c^t\) to reduce contributions from unreliable classes. A uniform fallback is used only when prototype reliability weights are zero for all valid classes. The resulting weights are denoted by \(\widetilde w_{i,c}^t(x)\), with their precise definition in Appendix~\ref{app:fhst_normalization}.

Let \(\mathcal B_{i,\mathrm{use}}^t\) contain minibatch samples with at least two valid non-target classes. The FHST loss is
\begin{equation}
\begin{aligned}
&\mathcal L_{\mathrm{FHST}}
=\frac{2\tau_h^2}{|\mathcal B_{i,\mathrm{use}}^t|}
\sum_{(x,y)\in\mathcal B_{i,\mathrm{use}}^t}
\sum_{c\in\mathcal N_t(y)}
\widetilde w_{i,c}^t(x)\\
&\quad\times\Bigl[
\sqrt{\max(P_{i,c}^{S,t}(x),\varepsilon_{\mathrm{num}})}
-\sqrt{\max(P_{i,c}^{T,t}(x),\varepsilon_{\mathrm{num}})}
\Bigr]^2.
\end{aligned}
\label{eq:fhst_loss}
\end{equation}
Here, \(\tau_h>0\) is the distillation temperature, and \(\varepsilon_{\mathrm{num}}=10^{-12}\) is the numerical floor for square roots and associated normalizations. The loss is zero when \(\mathcal B_{i,\mathrm{use}}^t\) is empty.

When numerical clipping is disabled and all matching weights are set to one, this loss reduces to a temperature-scaled squared Hellinger distance~\cite{ref23}. More generally, it computes a weighted sum over squared differences of square-root probabilities. For fixed weights, its form is symmetric under exchanging teacher and student distributions and remains bounded over a finite class set.

\subsection{Backbone Path: Drift-Conditioned Prototype Supervision}
\label{subsec:backbone_path}

The backbone path uses the same shared prototypes for discriminative supervision weighted by prototype reliability and class rarity. This loss bypasses the private head. An additional margin depends on the frequency change since the client's previous participation, global-backbone prototype teacher correctness, and the current self-normalized feature residual. Previous frequency records follow the definition in Section~\ref{subsec:fhst}. We first compute total variation:
\begin{equation}
\delta_i^t=\frac{1}{2}\sum_{c=1}^{C}
\left|\tilde{\pi}_{i,c}^t-\tilde{\pi}_{i,c}^{\mathrm{prev}}\right|.
\label{eq:frequency_variation}
\end{equation}
Thresholds \(\delta_{\min}\) and \(\delta_{\tau}\) linearly map this variation to a clipped drift gate \(g_{i,\mathrm{raw}}^t\in[0,1]\). The gate measures the overall frequency change between successive participations. Its precise definition is provided in Appendix~\ref{app:backbone_gating}.

Class-wise increase pressure is formed only when \(g_{i,\mathrm{raw}}^t>0\), retaining only increases relative to the previous participation:
\begin{equation}
\begin{aligned}
v_{i,c}^t
={}&\mathbf 1[g_{i,\mathrm{raw}}^t>0]\\
&\times\operatorname{clip}\!\left(
\left[\log
\frac{\max(\tilde{\pi}_{i,c}^t,\varepsilon_{\pi})}
{\max(\tilde{\pi}_{i,c}^{\mathrm{prev}},\varepsilon_{\pi})}
\right]_+,0,v_{\max}\right).
\end{aligned}
\label{eq:class_increase_pressure}
\end{equation}
Here, \([u]_+=\max(u,0)\), and \(v_{\max}\) limits the pressure induced by log-frequency ratios. The current pressure and gate are used directly for the present training round. Both are set to zero at a client's first participation or when no previous frequency record is available.

The ground-truth-class pressure \(v_{i,y}^t\) is normalized by the client's maximum class pressure to obtain \(\bar v_{i,y}^t\). This expresses the ground-truth-class pressure relative to the largest class pressure within the same client. Threshold \(\zeta\) filters weak normalized pressure. The frozen global backbone produces \(z_g^t(x)\); its maximum cosine similarity to valid prototypes determines the global-backbone prototype teacher prediction \(\hat y_{\mathrm{tea}}(x)\). Both definitions are provided in Appendix~\ref{app:backbone_gating}.

An additional margin is permitted only when the global-backbone prototype teacher predicts the ground-truth class correctly. The activation strength combines current drift, normalized pressure, prototype reliability, and global-backbone prototype teacher correctness:
\begin{equation}
s_i^t(x)=g_{i,\mathrm{raw}}^t\,
\bar v_{i,y}^t\,
\mathbf 1[\bar v_{i,y}^t\ge\zeta]\,
w_y^t\,
\mathbf 1[\hat y_{\mathrm{tea}}(x)=y].
\label{eq:margin_activation}
\end{equation}
This strength determines whether and to what extent a sample receives an additional margin. The feature residual further controls its magnitude. The raw feature residual is
\begin{equation}
e_i^t(x)=\frac{1}{d}
\left\|z_i^t(x)-\operatorname{sg}(z_g^t(x))\right\|_2^2.
\label{eq:raw_feature_residual}
\end{equation}
To control sensitivity to feature scale, we use the activation-weighted, detached mean residual of the current minibatch as the normalization scale \(S_i^t\). Its definition is provided in Appendix~\ref{app:backbone_gating}. The normalized and clipped feature residual is
\begin{equation}
d_{\mathrm{SN}}^t(x)=\operatorname{clip}\!\left(
\frac{e_i^t(x)}{\max(S_i^t,\varepsilon_{\mathrm{num}})},0,R
\right),
\label{eq:normalized_residual}
\end{equation}
where \(R\) is the residual clipping limit. The dynamic margin is
\begin{equation}
m_i^t(x)=\beta s_i^t(x)d_{\mathrm{SN}}^t(x),
\label{eq:dynamic_margin}
\end{equation}
where \(\beta\) controls the overall margin scale.

For samples whose ground-truth classes belong to \(\mathcal V_t\), prototype supervision requires at least two valid prototypes. Prototype logits are \(\ell_{i,c}^{P,t}(x)=\cos(z_i^t(x),p_c^t)/\tau_p\). The margin is subtracted only from the ground-truth logit:
\begin{equation}
\widetilde\ell_{i,c}^{P,t}(x)=
\begin{cases}
\ell_{i,y}^{P,t}(x)-m_i^t(x), & c=y,\\
\ell_{i,c}^{P,t}(x), & c\ne y.
\end{cases}
\label{eq:margin_adjusted_logits}
\end{equation}
Let \(\mathcal B_{i,P}^t\) denote minibatch samples with valid ground-truth prototypes. Let \(\ell_{\mathrm{ce}}\) denote per-sample cross-entropy over the valid prototype classes. The backbone loss is
\begin{equation}
\mathcal L_{\mathrm P}=
\frac{\displaystyle\sum_{(x,y)\in\mathcal B_{i,P}^t}
\omega_i^t(x)\,
\ell_{\mathrm{ce}}(\widetilde\ell_i^{P,t}(x),y)}
{\displaystyle\max\!\left(
\sum_{(x,y)\in\mathcal B_{i,P}^t}\omega_i^t(x),
\varepsilon_{\omega}\right)},
\label{eq:prototype_loss}
\end{equation}
where \(\omega_i^t(x)=w_y^t\chi(\tilde{\pi}_{i,y}^t)\) is the backbone sample weight, combining prototype reliability and class rarity, and \(\varepsilon_{\omega}=10^{-6}\). Additive smoothing ensures positive frequencies for all \(C\) classes. The rarity function divides \(\max(\tilde{\pi}_{i,c}^t,\varepsilon_{\pi})^{-1/2}\) by its mean over all \(C\) classes, then clips the result at three. The loss is zero when \(\mathcal B_{i,P}^t\) is empty or fewer than two valid prototypes are available.

Subtracting a margin from the ground-truth logit imposes an additional prototype discrimination requirement. When activation is positive and the normalized residual is below its clipping limit, the margin also backpropagates through \(d_{\mathrm{SN}}^t(x)\) to local features.

\subsection{Joint Optimization With Dual-Path Supervision}
\label{subsec:joint_optimization}

The complete local objective for client \(i\) at round \(t\) is
\begin{equation}
\mathcal L_i^t
=\mathcal L_{\mathrm{CE}}
+\lambda_B\mathcal L_{\mathrm{FD}}
+\lambda_F\mathcal L_{\mathrm{FHST}}
+\lambda_S\mathcal L_{\mathrm P},
\label{eq:joint_objective}
\end{equation}
where \(\lambda_B\), \(\lambda_F\), and \(\lambda_S\) weight feature distillation, FHST, and backbone prototype supervision, respectively. P-FGD constructs shared prototypes and prototype reliability weights; it is not a separate training loss. FHST and prototype supervision directly act on the private head and backbone, respectively. The current drift signal modulates only the additional margin within prototype supervision. Table~\ref{tab:gradient_scope} summarizes the direct gradient scope of each loss.

\begin{table}[!t]
    \caption{Direct Gradient Scope of the Joint Objective}
    \label{tab:gradient_scope}
    \centering
    \setlength{\tabcolsep}{3pt}
    \renewcommand{\arraystretch}{1.15}
    \begin{tabular}{@{}lccp{0.50\columnwidth}@{}}
        \hline
        Loss & \shortstack{Shared\\backbone}
        & \shortstack{Private\\head} & Role \\
        \hline
        \(\mathcal L_{\mathrm{CE}}\) & \(\checkmark\)
        & \(\checkmark\) & Current local supervision \\
        \(\mathcal L_{\mathrm{FD}}\) & \(\checkmark\)
        & --- & Round-wise global representation transfer \\
        \(\mathcal L_{\mathrm{FHST}}\) & ---
        & \(\checkmark\) & Semantic transfer to the private head \\
        \(\mathcal L_{\mathrm P}\) & \(\checkmark\)
        & --- & Prototype discrimination and drift-conditioned margin \\
        \hline
    \end{tabular}
    \par\smallskip
    \parbox{\columnwidth}{Check marks indicate direct backpropagation to the corresponding parameters; dashes indicate no direct gradient.}
\end{table}

The two paths have different direct gradient scopes. Detaching FHST input features gives \(\nabla_{\theta}\mathcal L_{\mathrm{FHST}}=0\). Backbone prototype supervision bypasses the private head, giving \(\nabla_{\phi_i}\mathcal L_{\mathrm P}=0\). Cross-entropy jointly optimizes both components and retains their coupling through the supervised task. Dual-path supervision therefore refers to how additional supervision is constructed and directly applied. The complete procedure is provided in Algorithm~\ref{alg:fedpds} in Appendix~\ref{app:training_algorithm}.

When valid prototypes are insufficient, FHST or backbone prototype supervision is skipped according to its eligibility conditions. If prototypes are available but a previous frequency record is missing, FHST and base prototype discrimination remain active. Only the additional dynamic margin is set to zero.

\subsection{Properties and Complexity}
\label{subsec:properties_complexity}

For fixed FHST non-target matching weights, FHST is nonnegative and symmetric under exchanging teacher and student distributions. Matching weights are nonnegative and sum to at most the number of valid non-target classes. Since class probabilities lie in \([0,1]\), the per-sample loss is bounded. Without numerical clipping and with all matching weights equal to one,
\begin{equation}
\mathcal L_{\mathrm{FHST}}(x)
=4\tau_h^2 H^2\!\left(P_i^{S,t}(x),P_i^{T,t}(x)\right),
\label{eq:hellinger_relation}
\end{equation}
where \(H^2(P,Q)=\tfrac12\sum_c(\sqrt{P_c}-\sqrt{Q_c})^2\) is the squared Hellinger distance. Ignoring numerical clipping, the general weighted loss satisfies
\begin{equation}
0\le\mathcal L_{\mathrm{FHST}}(x)
\le2\tau_h^2|\mathcal N_t(y)|.
\label{eq:fhst_bound}
\end{equation}
The loss vanishes when teacher and student distributions coincide and remains finite when they differ substantially.

To examine its local behavior, fix the matching weights and let \(q_c=P_{i,c}^{T,t}(x)>0\) and \(P_{i,c}^{S,t}(x)=q_c+\delta p_c\), with \(\sum_{c\in\mathcal N_t(y)}\delta p_c=0\). Write \(\delta p=(\delta p_c)_{c\in\mathcal N_t(y)}\). When numerical clipping is inactive and the student is close to the teacher,
\begin{equation}
\mathcal L_{\mathrm{FHST}}(x)
=\frac{\tau_h^2}{2}
\sum_{c\in\mathcal N_t(y)}
\widetilde w_{i,c}^t(x)\frac{(\delta p_c)^2}{q_c}
+O(\|\delta p\|_2^3).
\label{eq:local_quadratic_form}
\end{equation}
The term \(O(\|\delta p\|_2^3)\) is a third-order remainder in \(\delta p\). Thus, FHST generally induces a weighted local quadratic form. It recovers the standard Fisher information metric form only when all matching weights equal one.

The backbone margin also has an explicit bound. The drift gate, normalized class pressure, prototype reliability weight, and global-backbone prototype teacher correctness indicator lie in \([0,1]\). Since \(d_{\mathrm{SN}}^t(x)\le R\), for nonnegative \(\beta\),
\begin{equation}
0\le m_i^t(x)\le\beta R.
\label{eq:margin_bound}
\end{equation}
This bound controls only the magnitude of the additional margin.

Relative to base PFAKD, additional uploads contain class-wise feature sums, sample counts, and auxiliary class-frequency state. Additional downloads contain shared prototypes, a valid-class mask, and prototype reliability weights. With dense transmission over all \(C\) classes, the additional communication per participating client per round is
\begin{equation}
\Delta\operatorname{Comm}_{i,t}=O(Cd+C),
\label{eq:communication_complexity}
\end{equation}
where \(d\) is the backbone feature dimension. Upload and download overheads have the same asymptotic order. The server stores \(O(C)\) previous-participation frequency state per client and \(O(Cd)\) fast and slow prototype state.

\section{Experiments}
\label{sec:experiments}

\subsection{Experimental Setup}
\label{subsec:experimental_setup}

\textbf{Datasets.}
We evaluated FedPDS on two ten-class image datasets, CIFAR-10 and CINIC-10, and the six-class smartphone activity recognition dataset UCI Human Activity Recognition (HAR)~\cite{ref24}. For CIFAR-10, a class-stratified split with partition seed 2025 produced 45,000 training and 5,000 validation samples from the official training set. The official 10,000-sample test set was retained. CINIC-10 retained its official training, validation, and test splits, each containing 90,000 samples.

UCI HAR used six channels of body acceleration and angular velocity, with 128 samples per window at 50 Hz. To evaluate personalized models for the same users, windows from both official splits were pooled and regrouped by user. We first retained alternating windows according to signal overlap. We then partitioned the source sequences within each user--activity group using 60\%/20\%/20\% boundaries and removed neighboring windows at split boundaries. This produced 2,961/752/992 training/validation/test windows. No cross-pool duplicate windows or shared 64-sample overlap segments were detected. Channel normalization was fitted separately for each user using only that user's training pool. For all three tasks, client-specific class-conditional candidate pools were fixed, and controlled resampling changed only round-wise class-sampling probabilities.

\textbf{Comparison methods.}
We compared FedPDS with nine external baselines: FedAvg, SCAFFOLD, Ditto, FedRep, FedPAC, FedProto, Flash, FedDrift, and FedCCFA. Base PFAKD served as an internal baseline for assessing improvements over the underlying method. Comparisons used repository implementations under a common data protocol.

\textbf{Federated learning settings.}
Each image task used 50 clients, with 10 participating per round. At each participation, a client sampled 500 training examples and 200 examples for dynamic test evaluation. The training batch size was 128. UCI HAR treated each of the 30 real users as a client, with six participating per round. Each participation sampled 64 training and 32 dynamic test windows, using a training batch size of 32. Real users were not subdivided into 50 artificial clients.

All tasks used 200 communication rounds and five epochs in the base local training stage, with a 20\% participation rate. Participation was scheduled without replacement within five-round blocks, giving every client exactly 40 participations over 200 rounds. Image tasks additionally selected two clients from each of five drift groups per round; UCI HAR did not impose this group-wise constraint. Initial class proportions were generated using a Dirichlet distribution with concentration \(\alpha=0.5\). Fixed sample pools could be reused across rounds. Sampling with replacement was allowed when a within-class quota exceeded the available pool size.

\textbf{Controlled class-proportion drift scenarios.}
Let \(\pi_i^0\) and \(\pi_i^\star\) denote the initial and target class proportions of client \(i\). Round-wise proportions were
\begin{equation}
\pi_i^t=(1-b_i(t))\pi_i^0+b_i(t)\pi_i^\star,
\label{eq:drift_interpolation}
\end{equation}
where \(b_i(t)\in[0,1]\) is the drift interpolation coefficient and controls interpolation between the initial and target distributions. Values of zero and one recover the initial and target proportions, respectively. Intermediate values yield their convex combination.

For linear drift (Linear), \(b_i(t)\) increased linearly from zero to one between each group's starting round and the round 49 steps later, then remained one. For staggered abrupt drift (Abrupt), it switched directly from zero to one at each group's designated transition round. For periodic drift (Periodic), it followed a cosine schedule between zero and one with a 50-round period from the group-specific starting round. For synchronized abrupt drift (Sync), all clients switched from zero to one at round 100.

\textbf{Evaluation protocol.}
We report means and sample standard deviations (SDs) across training runs. Test evaluation followed local training and server updates in each round. Methods with shared parameters received the updated shared parameters before evaluation, while private components were retained according to each method's definition.

Round-wise personalized test accuracy was weighted by the numbers of test samples evaluated on participating clients. Main-window accuracy then averaged these round-wise personalized test accuracies equally over the predefined evaluation window. Linear, staggered abrupt, and periodic scenarios used rounds 51--200; synchronized abrupt drift used rounds 100--200. Static experiments evaluated all clients every round and averaged rounds 191--200. Image tasks used 200 test samples per client under fixed class proportions. UCI HAR evaluated each user's complete local test pool without duplicate counting.

\textbf{Implementation details.}
Image tasks used three-layer two-dimensional convolutional neural networks (CNNs). UCI HAR used a three-layer one-dimensional CNN with \(6\times128\) inputs and adaptive pooling to obtain 256-dimensional representations. PFAKD, FedPDS, and FedRep used two-layer private heads with dimensions \(256\rightarrow64\rightarrow C\). Implementations of FedPAC, FedProto, and FedCCFA defined the final \(64\rightarrow C\) layer as the head and included the preceding fully connected layer in the feature extractor. FedProto retained the entire model locally without parameter averaging. All methods started from identical end-to-end weights within each matched run.

We used stochastic gradient descent (SGD) with a learning rate of 0.01, weight decay of \(5\times10^{-4}\), and momentum of 0.9. SCAFFOLD instead used SGD without momentum. FedPDS optimized \(\mathcal L_{\mathrm{CE}}+0.5\mathcal L_{\mathrm{FD}}+\mathcal L_{\mathrm{FHST}}+\mathcal L_{\mathrm P}\). The geometric-correction warm-up lasted 15 rounds. The prototype temperature and FHST distillation temperature were 0.2 and 1, respectively. Complete method hyperparameters and current drift-signal settings are provided in Appendix~\ref{app:hyperparameters}, Table~\ref{tab:hyperparameters}.

\subsection{Results and Analysis}
\label{subsec:experimental_results}

Table~\ref{tab:dynamic_main} compares main-window accuracy across three datasets and four controlled drift scenarios. FedPDS achieved the highest mean accuracy in 11 of the 12 dataset--scenario combinations, indicating favorable overall personalized classification performance under the evaluated dynamic protocols.

\begin{table*}[!t]
\caption{Main-Window Accuracy Under Four Controlled Class-Proportion Drift Scenarios (\%)}
\label{tab:dynamic_main}
\centering
\footnotesize
\setlength{\tabcolsep}{1.2pt}
\renewcommand{\arraystretch}{1.15}
\begin{tabular*}{\textwidth}{@{\extracolsep{\fill}}l*{12}{c}@{}}
\toprule
 & \multicolumn{4}{c}{\textbf{CIFAR-10}} & \multicolumn{4}{c}{\textbf{CINIC-10}} & \multicolumn{4}{c}{\textbf{UCI HAR}} \\
\cmidrule(lr){2-5}\cmidrule(lr){6-9}\cmidrule(lr){10-13}
Method & Linear & Abrupt & Periodic & Sync & Linear & Abrupt & Periodic & Sync & Linear & Abrupt & Periodic & Sync \\
\midrule
Ditto & \mbox{68.01\textpm{}0.14} & \mbox{69.54\textpm{}0.22} & \mbox{66.53\textpm{}0.05} & \mbox{71.18\textpm{}0.11} & \mbox{61.40\textpm{}0.50} & \mbox{63.38\textpm{}0.49} & \mbox{59.38\textpm{}0.43} & \textbf{\mbox{65.03\textpm{}0.61}} & \mbox{80.14\textpm{}0.81} & \mbox{81.68\textpm{}1.04} & \mbox{79.04\textpm{}0.74} & \mbox{82.85\textpm{}1.56} \\
FedPAC & \mbox{67.38\textpm{}0.22} & \mbox{67.34\textpm{}0.21} & \mbox{62.53\textpm{}0.18} & \mbox{69.92\textpm{}0.34} & \mbox{60.21\textpm{}0.12} & \mbox{60.27\textpm{}0.04} & \mbox{55.14\textpm{}0.12} & \mbox{62.40\textpm{}0.34} & \mbox{81.80\textpm{}1.25} & \mbox{81.83\textpm{}1.51} & \mbox{78.06\textpm{}1.02} & \mbox{82.72\textpm{}0.86} \\
Flash & \mbox{61.62\textpm{}0.52} & \mbox{61.21\textpm{}0.56} & \mbox{62.07\textpm{}0.42} & \mbox{64.24\textpm{}0.71} & \mbox{49.72\textpm{}0.12} & \mbox{49.25\textpm{}0.14} & \mbox{49.91\textpm{}0.24} & \mbox{52.39\textpm{}0.28} & \mbox{72.65\textpm{}1.70} & \mbox{73.62\textpm{}1.39} & \mbox{71.30\textpm{}1.44} & \mbox{76.00\textpm{}0.36} \\
FedDrift & \mbox{59.93\textpm{}0.25} & \mbox{59.29\textpm{}0.42} & \mbox{60.13\textpm{}0.16} & \mbox{62.73\textpm{}0.07} & \mbox{48.55\textpm{}0.61} & \mbox{48.37\textpm{}0.64} & \mbox{48.49\textpm{}0.50} & \mbox{51.21\textpm{}0.66} & \mbox{70.42\textpm{}1.16} & \mbox{71.27\textpm{}1.13} & \mbox{69.44\textpm{}1.49} & \mbox{74.69\textpm{}3.12} \\
FedAvg & \mbox{59.88\textpm{}0.23} & \mbox{59.29\textpm{}0.41} & \mbox{60.18\textpm{}0.20} & \mbox{62.45\textpm{}0.26} & \mbox{48.56\textpm{}0.58} & \mbox{48.39\textpm{}0.64} & \mbox{48.47\textpm{}0.45} & \mbox{51.24\textpm{}0.65} & \mbox{70.66\textpm{}1.35} & \mbox{71.45\textpm{}1.08} & \mbox{69.75\textpm{}1.49} & \mbox{73.64\textpm{}1.26} \\
FedCCFA & \mbox{56.68\textpm{}0.40} & \mbox{57.40\textpm{}0.41} & \mbox{55.54\textpm{}0.67} & \mbox{60.10\textpm{}0.82} & \mbox{47.11\textpm{}0.55} & \mbox{48.00\textpm{}0.78} & \mbox{45.76\textpm{}0.47} & \mbox{50.49\textpm{}0.39} & \mbox{67.40\textpm{}1.37} & \mbox{69.28\textpm{}1.27} & \mbox{66.40\textpm{}1.38} & \mbox{71.09\textpm{}1.68} \\
PFAKD & \mbox{52.79\textpm{}0.97} & \mbox{55.50\textpm{}1.11} & \mbox{50.73\textpm{}1.42} & \mbox{55.17\textpm{}1.27} & \mbox{53.15\textpm{}0.46} & \mbox{56.71\textpm{}0.40} & \mbox{51.45\textpm{}0.45} & \mbox{56.38\textpm{}0.59} & \mbox{77.90\textpm{}1.93} & \mbox{79.48\textpm{}1.69} & \mbox{76.40\textpm{}1.70} & \mbox{80.38\textpm{}1.36} \\
FedProto & \mbox{52.12\textpm{}0.59} & \mbox{54.22\textpm{}0.49} & \mbox{49.55\textpm{}0.55} & \mbox{55.37\textpm{}0.68} & \mbox{51.08\textpm{}0.28} & \mbox{52.68\textpm{}0.31} & \mbox{48.54\textpm{}0.31} & \mbox{53.42\textpm{}0.23} & \mbox{75.01\textpm{}0.83} & \mbox{74.91\textpm{}0.53} & \mbox{72.47\textpm{}1.21} & \mbox{75.29\textpm{}0.14} \\
FedRep & \mbox{39.38\textpm{}0.30} & \mbox{43.22\textpm{}0.52} & \mbox{38.26\textpm{}0.27} & \mbox{42.48\textpm{}0.05} & \mbox{42.50\textpm{}0.43} & \mbox{45.86\textpm{}0.54} & \mbox{41.24\textpm{}0.84} & \mbox{44.76\textpm{}0.50} & \mbox{70.89\textpm{}2.80} & \mbox{73.05\textpm{}2.82} & \mbox{69.98\textpm{}1.56} & \mbox{75.42\textpm{}2.57} \\
SCAFFOLD & \mbox{37.53\textpm{}1.02} & \mbox{37.41\textpm{}0.96} & \mbox{37.37\textpm{}0.98} & \mbox{39.98\textpm{}1.22} & \mbox{32.14\textpm{}0.60} & \mbox{32.28\textpm{}0.70} & \mbox{31.77\textpm{}0.69} & \mbox{34.50\textpm{}0.63} & \mbox{53.97\textpm{}0.87} & \mbox{56.13\textpm{}0.85} & \mbox{53.28\textpm{}0.83} & \mbox{60.34\textpm{}0.29} \\
\rowcolor{FedPDSRow}
\textbf{FedPDS} & \textbf{\mbox{70.51\textpm{}0.27}} & \textbf{\mbox{71.83\textpm{}0.27}} & \textbf{\mbox{69.15\textpm{}0.19}} & \textbf{\mbox{73.54\textpm{}0.46}} & \textbf{\mbox{62.40\textpm{}0.55}} & \textbf{\mbox{63.67\textpm{}0.87}} & \textbf{\mbox{60.32\textpm{}0.65}} & \mbox{64.85\textpm{}0.56} & \textbf{\mbox{85.69\textpm{}0.37}} & \textbf{\mbox{86.46\textpm{}0.52}} & \textbf{\mbox{84.26\textpm{}0.56}} & \textbf{\mbox{87.62\textpm{}0.45}} \\
\bottomrule
\end{tabular*}
\par\smallskip
\parbox{\textwidth}{Values are mean \(\pm\) sample standard deviation across training runs. Bold indicates the highest mean in each column. Image tasks evaluate 10 of 50 clients per round; UCI HAR evaluates six of 30 users. Abrupt and Sync denote staggered and synchronized abrupt drift. Linear, Abrupt, and Periodic average rounds 51--200; Sync averages rounds 100--200. Higher accuracy is better. FedProto and FedCCFA use the repository adaptations.}
\end{table*}

Averaging equally across the four scenarios, FedPDS achieved 71.26\%, 62.81\%, and 86.01\% on CIFAR-10, CINIC-10, and UCI HAR, respectively. These results exceeded base PFAKD by 17.71, 8.39, and 7.47 percentage points. Improvements over the base method were observed in both image and sensor classification tasks.

The corresponding four-scenario average gains over Ditto were 2.44, 0.51, and 5.08 percentage points. On UCI HAR, FedPAC was the strongest external baseline by four-scenario average accuracy. FedPDS exceeded it by 4.90 percentage points, with gains of 3.89--5.22 points over the strongest external baseline in each scenario. Gains varied across tasks. Differences from Ditto were smaller on CINIC-10, where Ditto achieved a higher mean under synchronized abrupt drift. The predefined window averages measure prediction performance throughout changing class proportions, rather than only the accuracy of the final-round model.

Table~\ref{tab:static_personalization} examines compatibility with fixed class proportions. FedPDS exceeded base PFAKD in late-stage personalized test accuracy by 24.80, 16.62, and 10.70 percentage points on CIFAR-10, CINIC-10, and UCI HAR, respectively. All paired dataset--run differences were positive. No static accuracy degradation was observed relative to PFAKD under these settings.

\begin{table}[!t]
\caption{Personalized Test Accuracy Under Fixed Class Proportions (\%)}
\label{tab:static_personalization}
\centering
\footnotesize
\setlength{\tabcolsep}{1pt}
\renewcommand{\arraystretch}{1.12}
\begin{tabular*}{\columnwidth}{@{\extracolsep{\fill}}lccc@{}}
\toprule
Dataset & PFAKD & FedPDS & Paired gain (pp) \\
\midrule
CIFAR-10 & 48.07\textpm{}1.19 & \textbf{72.88\textpm{}0.15} & +24.80\textpm{}1.17 \\
CINIC-10 & 49.21\textpm{}0.86 & \textbf{65.83\textpm{}0.26} & +16.62\textpm{}0.74 \\
UCI HAR & 53.66\textpm{}1.05 & \textbf{64.36\textpm{}2.06} & +10.70\textpm{}2.85 \\
\bottomrule
\end{tabular*}
\par\smallskip
\parbox{\columnwidth}{Each run averages sample-weighted accuracy over all clients in rounds 191--200. Values summarize training runs. Image tasks evaluate all 50 clients with 200 test samples each. UCI HAR evaluates all 30 users over 992 distinct test windows, weighted by local pool size. Gains are paired by run; pp denotes percentage points. Bold marks the higher mean.}
\end{table}

\begin{figure}[!t]
    \centering
    \includegraphics[width=\columnwidth]{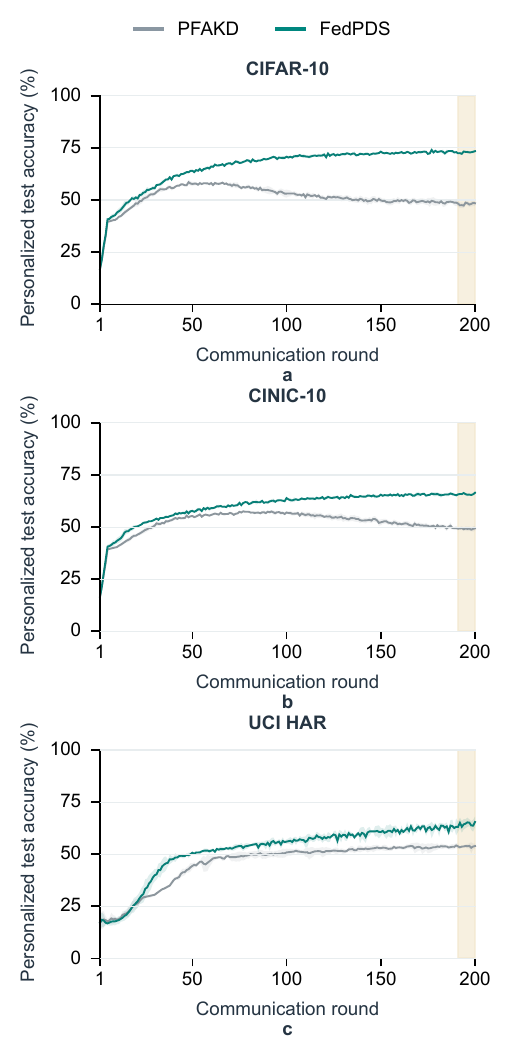}
    \caption{Personalized learning curves under fixed class proportions. Panels (a)--(c) correspond to CIFAR-10, CINIC-10, and UCI HAR. Lines and shaded bands show round-wise means and \(\pm1\) sample standard deviation across training runs. All 200 rounds are shown without smoothing; the highlighted interval marks rounds 191--200. Evaluation covers all clients, using the static protocol described in Section~\ref{subsec:experimental_setup}.}
    \label{fig:static_curves}
\end{figure}

Fig.~\ref{fig:static_curves} shows that PFAKD's accuracy on CIFAR-10 and CINIC-10 declined after reaching higher intermediate values, whereas FedPDS maintained higher late-stage accuracy. On UCI HAR, FedPDS achieved \(64.36\pm2.06\%\) over the final ten rounds, compared with \(53.66\pm1.05\%\) for PFAKD. In the extended static comparison on CIFAR-10, FedPDS achieved \(72.88\pm0.15\%\), exceeding all nine evaluated external baselines and base PFAKD. Further comparisons and analysis are provided in Appendix~\ref{app:static_comparison}.

Table~\ref{tab:dual_path_ablation} compares four supervision configurations. A0 is the base method without either additional path; A1 enables only private-head FHST; A2 enables only backbone prototype supervision; and A3 (FedPDS) enables both paths. A3 and P1 are experiment identifiers for the same complete FedPDS configuration; P1 is used in the dynamic-margin ablation in Appendix~\ref{app:margin_ablation}. The A3--A1 comparison measures the combined benefit of adding backbone supervision when FHST and shared prototype construction are already present.

\begin{table}[!t]
\caption{Dual-Path Configuration Comparison Across Three Datasets (\%)}
\label{tab:dual_path_ablation}
\centering
\footnotesize
\setlength{\tabcolsep}{1pt}
\renewcommand{\arraystretch}{1.12}
\begin{tabular*}{\columnwidth}{@{\extracolsep{\fill}}lcccc@{}}
\toprule
Scenario & A0 & A1 & A2 & \shortstack{A3\\(FedPDS)} \\
\midrule
\multicolumn{5}{l}{\textbf{CIFAR-10}} \\
Linear & 52.79\textpm{}0.97 & 57.45\textpm{}1.05 & 66.19\textpm{}0.07 & \textbf{70.51\textpm{}0.27} \\
Abrupt & 55.50\textpm{}1.11 & 61.10\textpm{}1.09 & 68.88\textpm{}0.17 & \textbf{71.83\textpm{}0.27} \\
Periodic & 50.73\textpm{}1.42 & 55.30\textpm{}1.23 & 64.64\textpm{}0.18 & \textbf{69.15\textpm{}0.19} \\
Sync & 55.17\textpm{}1.27 & 60.41\textpm{}1.09 & 70.13\textpm{}0.15 & \textbf{73.54\textpm{}0.46} \\
Avg. & 53.55\textpm{}1.17 & 58.56\textpm{}1.10 & 67.46\textpm{}0.09 & \textbf{71.26\textpm{}0.29} \\
\addlinespace[2pt]
\multicolumn{5}{l}{\textbf{CINIC-10}} \\
Linear & 53.15\textpm{}0.46 & 55.73\textpm{}0.96 & 61.12\textpm{}0.21 & \textbf{62.40\textpm{}0.55} \\
Abrupt & 56.71\textpm{}0.40 & 59.11\textpm{}0.38 & 63.03\textpm{}0.12 & \textbf{63.67\textpm{}0.87} \\
Periodic & 51.45\textpm{}0.45 & 53.57\textpm{}0.81 & 59.32\textpm{}0.18 & \textbf{60.32\textpm{}0.65} \\
Sync & 56.38\textpm{}0.59 & 59.48\textpm{}1.03 & 64.04\textpm{}0.11 & \textbf{64.85\textpm{}0.56} \\
Avg. & 54.42\textpm{}0.47 & 56.97\textpm{}0.79 & 61.88\textpm{}0.11 & \textbf{62.81\textpm{}0.65} \\
\addlinespace[2pt]
\multicolumn{5}{l}{\textbf{UCI HAR}} \\
Linear & 77.90\textpm{}1.93 & 77.94\textpm{}1.59 & 85.02\textpm{}0.31 & \textbf{85.69\textpm{}0.37} \\
Abrupt & 79.48\textpm{}1.69 & 79.67\textpm{}1.88 & 85.91\textpm{}0.65 & \textbf{86.46\textpm{}0.52} \\
Periodic & 76.40\textpm{}1.70 & 76.55\textpm{}1.55 & 83.54\textpm{}0.55 & \textbf{84.26\textpm{}0.56} \\
Sync & 80.38\textpm{}1.36 & 80.70\textpm{}1.73 & 86.87\textpm{}0.54 & \textbf{87.62\textpm{}0.45} \\
Avg. & 78.54\textpm{}1.58 & 78.71\textpm{}1.63 & 85.33\textpm{}0.51 & \textbf{86.01\textpm{}0.47} \\
\bottomrule
\end{tabular*}
\par\smallskip
\parbox{\columnwidth}{Values are means and sample standard deviations across training runs. A1 enables FHST only; A2 enables backbone supervision only; A3 enables both. A0 is base PFAKD; A3 is FedPDS. Avg. equally averages the four scenarios within each run before run-wise summarization. Main windows follow Table~\ref{tab:dynamic_main}.}
\end{table}

On CIFAR-10 and CINIC-10, FedPDS achieved four-scenario average accuracies of 71.26\% and 62.81\%. Its paired gains over A1, computed within each run after averaging the four scenarios, were \(12.69\pm1.38\) and \(5.84\pm0.17\) percentage points. FedPDS had higher means in all four scenarios on both datasets. These comparisons support the combined contribution of backbone prototype discrimination and its current-drift-conditioned margin when FHST and common prototype construction are retained.

On UCI HAR, the four-scenario averages of A0, A1, and FedPDS were 78.54\%, 78.71\%, and 86.01\%. A0 and A1 had similar means, while FedPDS exceeded A1 by a paired \(7.29\pm1.53\) percentage points across scenario-averaged run results. FedPDS also had higher means in all four scenarios. The P1--P0 contrast, which retained base prototype supervision, showed that the additional dynamic margin provided smaller, task-dependent gains. Its effect was close to zero on CINIC-10 (Appendix~\ref{app:margin_ablation}, Table~\ref{tab:margin_ablation}).

On CIFAR-10, removing only the current class-frequency term from the FHST teacher reduced main-window accuracy in all four dynamic scenarios. With the same backbone supervision, FedPDS also exceeded the tested simple frequency-ratio bias correction. These results support the contribution of current-frequency conditioning in the evaluated FHST configuration. Matched settings and results are reported in Appendix~\ref{app:frequency_conditioning}, Fig.~\ref{fig:frequency_conditioning}, and Table~\ref{tab:frequency_conditioning}.

To distinguish prototype construction from merely adding prototype supervision, we conducted a matched replacement experiment on CIFAR-10. Both configurations retained cross-entropy, feature distillation, FHST, backbone prototype discrimination, and the same current-drift-conditioned margin rules. The plain-prototype configuration set the fast and slow prototype EMA coefficients to 0.95, reducing fast--slow prototype fusion to a single-timescale EMA. It disabled geometric correction and reliability gating, assigning reliability one to all valid classes. Other training parameters, data protocols, and participation schedules were unchanged.

\begin{table}[!t]
\caption{Matched P-FGD Replacement With Prototype Supervision Retained on CIFAR-10}
\label{tab:prototype_replacement}
\centering
\footnotesize
\setlength{\tabcolsep}{1pt}
\renewcommand{\arraystretch}{1.12}
\begin{tabular*}{\columnwidth}{@{\extracolsep{\fill}}lccc@{}}
\toprule
Scenario & Plain proto. (\%) & FedPDS (\%) & Paired gain (pp) \\
\midrule
Linear & 65.19\textpm{}1.35 & \textbf{70.51\textpm{}0.27} & +5.32\textpm{}1.17 \\
Abrupt & 69.62\textpm{}0.50 & \textbf{71.83\textpm{}0.27} & +2.21\textpm{}0.26 \\
Periodic & 63.37\textpm{}1.55 & \textbf{69.15\textpm{}0.19} & +5.77\textpm{}1.53 \\
Sync & 71.14\textpm{}0.90 & \textbf{73.54\textpm{}0.46} & +2.40\textpm{}0.46 \\
\bottomrule
\end{tabular*}
\par\smallskip
\parbox{\columnwidth}{Values are means and sample standard deviations across training runs. Paired gains are computed as FedPDS minus the matched plain-prototype configuration within each run before summarization. Abrupt and Sync denote staggered and synchronized abrupt drift. Both configurations retain FHST, backbone prototype supervision, and the current-drift-conditioned margin rules.}
\end{table}

As shown in Table~\ref{tab:prototype_replacement}, FedPDS achieved higher main-window accuracy for every run in every scenario while prototype supervision was retained. Average gains were 5.32 and 5.77 percentage points for linear and periodic drift, and 2.21 and 2.40 points for staggered and synchronized abrupt drift. These results support the benefit of the combined P-FGD prototype construction and reliability weighting beyond prototype supervision alone.

\textbf{One-factor sensitivity analysis.}
We varied one parameter at a time on the CIFAR-10 linear validation stream, retaining 50 clients, 10 participants per round, 200 rounds, and five local epochs. Each of six parameters had three tested values. The default configuration was evaluated once in each matched set of experiments and reused across panels, giving 13 unique configurations.

\begin{figure}[!t]
    \centering
    \includegraphics[width=\columnwidth]{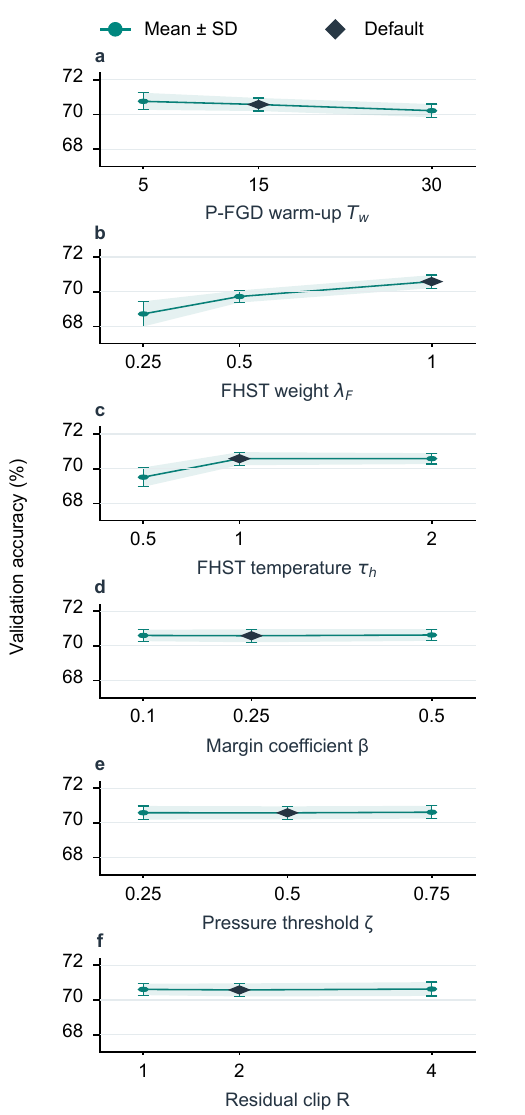}
    \caption{One-factor sensitivity of FedPDS on the CIFAR-10 linear validation stream. Panels (a)--(f) vary P-FGD warm-up \(T_w\in\{5,15,30\}\), FHST weight \(\lambda_F\in\{0.25,0.5,1\}\), FHST temperature \(\tau_h\in\{0.5,1,2\}\), margin coefficient \(\{0.1,0.25,0.5\}\), normalized pressure threshold \(\{0.25,0.5,0.75\}\), and residual clipping limit \(\{1,2,4\}\). Accuracy is averaged over rounds 51--200. Points and lines show means across training runs; error bars and bands indicate \(\pm1\) sample standard deviation. Dark diamonds mark the shared default runs, which achieved \(70.58\pm0.38\%\).}
    \label{fig:sensitivity}
\end{figure}

Among the tested values in Fig.~\ref{fig:sensitivity}, reducing the FHST weight from 1 to 0.25 lowered mean validation accuracy from 70.58\% to 68.72\%. Temperatures of 1 and 2 produced similar results, whereas a temperature of 0.5 yielded 69.52\%. These observations are consistent with the positive contribution of FHST in the CIFAR-10 ablation: sufficient semantic-transfer strength benefited this setting, while the lower-temperature configuration performed less well. Warm-up durations of 5, 15, and 30 rounds produced mean accuracies within 70.22--70.76\%.

Varying the margin coefficient, normalized pressure threshold, and residual clipping limit produced respective mean accuracy ranges of 70.58--70.62\%, 70.58--70.62\%, and 70.58--70.63\%. Thus, local perturbations around the tested defaults had small effects on average accuracy for these three margin parameters.

To examine different label-skew settings, we evaluated CIFAR-10 dynamic protocols with Dirichlet concentrations \(\alpha\in\{0.2,0.5,1.0\}\) under all four drift scenarios. Each concentration compared PFAKD, Ditto, and FedPDS using the same main-window metric. Results for \(\alpha=0.5\) were reused from the main experiments; the other two settings retained unchanged method hyperparameters.

\begin{table}[!t]
\caption{CIFAR-10 Main-Window Accuracy Under Different Dirichlet Concentrations (\%)}
\label{tab:heterogeneity}
\centering
\footnotesize
\setlength{\tabcolsep}{1pt}
\renewcommand{\arraystretch}{1.12}
\begin{tabular*}{\columnwidth}{@{\extracolsep{\fill}}lcccc@{}}
\toprule
Method & Linear & Abrupt & Periodic & Sync \\
\midrule
\multicolumn{5}{l}{\textbf{\(\alpha=0.2\)}} \\
PFAKD & 63.56\textpm{}0.80 & 68.03\textpm{}0.85 & 61.08\textpm{}1.00 & 67.53\textpm{}1.10 \\
Ditto & 73.94\textpm{}0.32 & 76.32\textpm{}0.14 & 72.30\textpm{}0.30 & \textbf{77.09\textpm{}0.25} \\
\rowcolor{FedPDSRow}
FedPDS & \textbf{75.07\textpm{}0.55} & \textbf{76.54\textpm{}0.49} & \textbf{73.20\textpm{}0.67} & 76.57\textpm{}0.46 \\
\addlinespace[2pt]
\multicolumn{5}{l}{\textbf{\(\alpha=0.5\)}} \\
PFAKD & 52.79\textpm{}0.97 & 55.50\textpm{}1.11 & 50.73\textpm{}1.42 & 55.17\textpm{}1.27 \\
Ditto & 68.01\textpm{}0.14 & 69.54\textpm{}0.22 & 66.53\textpm{}0.05 & 71.18\textpm{}0.11 \\
\rowcolor{FedPDSRow}
FedPDS & \textbf{70.51\textpm{}0.27} & \textbf{71.83\textpm{}0.27} & \textbf{69.15\textpm{}0.19} & \textbf{73.54\textpm{}0.46} \\
\addlinespace[2pt]
\multicolumn{5}{l}{\textbf{\(\alpha=1.0\)}} \\
PFAKD & 48.43\textpm{}1.10 & 49.71\textpm{}0.63 & 47.81\textpm{}1.38 & 49.19\textpm{}0.89 \\
Ditto & \textbf{65.02\textpm{}0.28} & 65.85\textpm{}0.27 & \textbf{64.39\textpm{}0.31} & 67.24\textpm{}0.35 \\
\rowcolor{FedPDSRow}
FedPDS & 64.60\textpm{}0.36 & \textbf{66.74\textpm{}0.29} & 63.86\textpm{}0.39 & \textbf{67.67\textpm{}0.37} \\
\bottomrule
\end{tabular*}
\par\smallskip
\parbox{\columnwidth}{Values summarize training runs as mean and sample standard deviation. Bold marks the highest mean within each concentration and scenario. Main windows follow Table~\ref{tab:dynamic_main}. Methods share trajectories within each concentration. The maximum-total-variation target-construction rule is unchanged, so varying \(\alpha\) affects both initial label skew and drift magnitude.}
\end{table}

\begin{figure}[!t]
    \centering
    \includegraphics[width=\columnwidth]{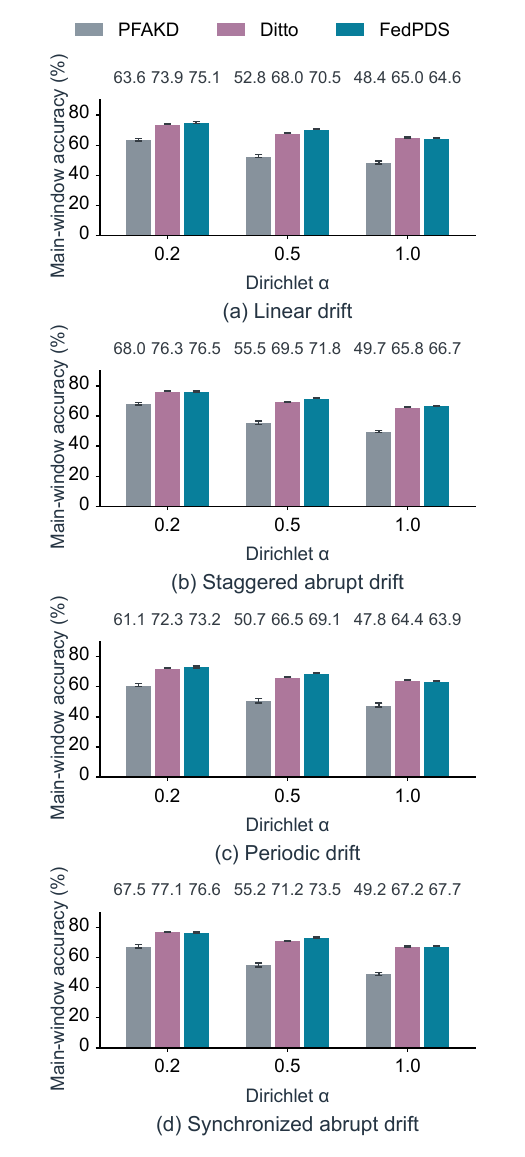}
    \caption{CIFAR-10 personalized test accuracy under different Dirichlet concentrations. Panels (a)--(d) show linear, staggered abrupt, periodic, and synchronized abrupt drift. Bars show mean main-window accuracy across training runs, with \(\pm1\) sample standard deviation. Gray, purple, and blue bars denote PFAKD, Ditto, and FedPDS. The first three scenarios use rounds 51--200; synchronized abrupt drift uses rounds 100--200. Methods share the same class-proportion trajectories within each concentration. Changing \(\alpha\) changes both initial label skew and drift magnitude under the fixed target-construction rule.}
    \label{fig:heterogeneity}
\end{figure}

Table~\ref{tab:heterogeneity} and Fig.~\ref{fig:heterogeneity} show that FedPDS exceeded PFAKD in all 12 settings by 8.51--18.49 percentage points. It exceeded Ditto in nine settings. For \(\alpha=0.2,0.5,1.0\), its four-scenario average accuracies were 75.35\%, 71.26\%, and 65.72\%, with average differences from Ditto of \(+0.44\), \(+2.44\), and \(+0.09\) percentage points. Its relative advantage was largest at the original main-experiment setting, \(\alpha=0.5\).

Absolute accuracy decreased with increasing \(\alpha\) for all three methods under these protocols, whereas FedPDS's advantage over Ditto was nonmonotonic. FedPDS was lower than Ditto by 0.52 points under synchronized abrupt drift at \(\alpha=0.2\), and by 0.42 and 0.53 points under linear and periodic drift at \(\alpha=1.0\). Changing \(\alpha\) affected both initial label skew and drift magnitude. These comparisons therefore evaluate the two changes together rather than isolating either factor.

\begin{figure}[!t]
    \centering
    \includegraphics[width=\columnwidth]{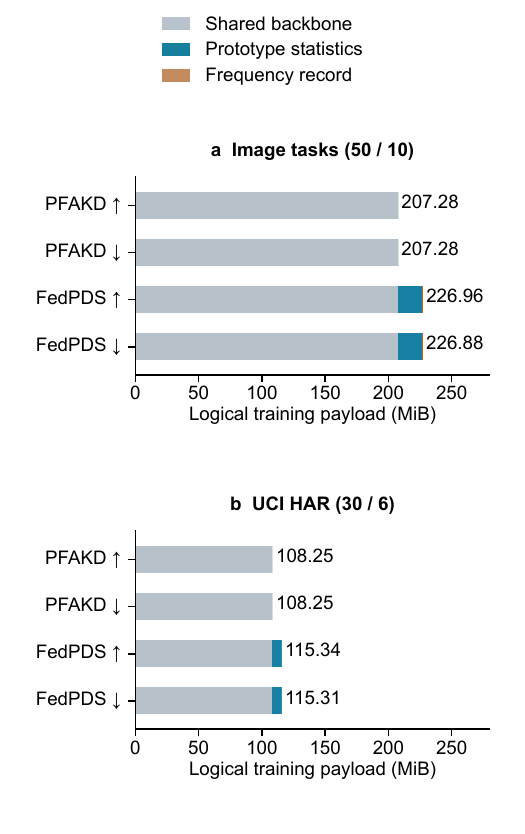}
    \caption{Cumulative logical training payload of PFAKD and FedPDS. Panel (a) shows the configuration shared by the two image tasks; panel (b) shows UCI HAR. Each panel contains upload and download bars for both methods. Arrows \(\uparrow\) and \(\downarrow\) indicate upload and download. Gray, blue, and brown segments represent shared-backbone parameters, prototype statistics, and historical class-frequency records. Payload is calculated from the fixed participation schedules and message tensor specifications for one 200-round run. Totals are identical across runs, so no error bars are shown.}
    \label{fig:communication_payload}
\end{figure}

\textbf{Communication cost.}
Fig.~\ref{fig:communication_payload} decomposes cumulative logical training payload by transmission direction and message type. Under the model and 50/10-client configuration shared by the two image tasks, PFAKD and FedPDS required 414.55 and 453.84 MiB over 200 rounds, respectively. FedPDS added 39.29 MiB, or 9.48\%. Under the six-channel one-dimensional CNN, six-class, and 30/6-user configuration of UCI HAR, totals were 216.50 and 230.65 MiB, with a reported increase of 14.14 MiB, or 6.53\%.

Shared-backbone payload was identical between methods. Additional messages primarily contained prototype statistics and historical class-frequency records. These added approximately 39.14 and 0.151 MiB for image tasks, and 14.09 and 0.054 MiB for UCI HAR. Frequency-record segments are thin under the common horizontal scale because their payload is small. Private classification heads remained on clients.

\begin{figure}[!t]
    \centering
    \includegraphics[width=\columnwidth]{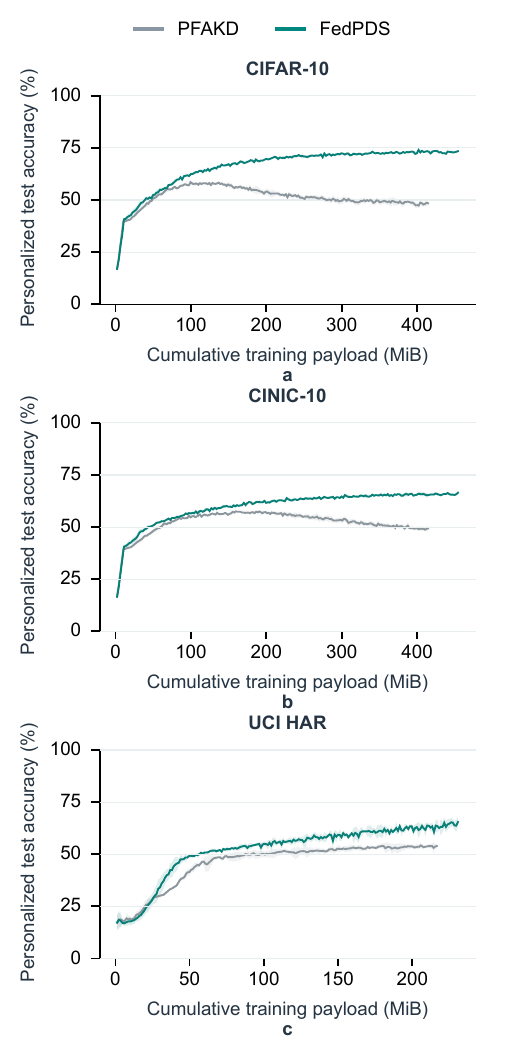}
    \caption{Static personalized test accuracy versus cumulative logical training payload. Panels (a)--(c) show CIFAR-10, CINIC-10, and UCI HAR. The horizontal axis uses each task's actual model and participation schedule. The vertical axis is sample-weighted accuracy over all local clients: 50 clients for image tasks and the complete local test pools of 30 users for UCI HAR. Gray and teal lines denote PFAKD and FedPDS; bands show \(\pm1\) sample standard deviation across training runs. All 200 rounds are retained without smoothing or interpolation to a common payload grid. Evaluation-time copying and network protocol overhead are excluded.}
    \label{fig:accuracy_payload}
\end{figure}

Fig.~\ref{fig:accuracy_payload} relates static accuracy to cumulative logical training payload. Table~\ref{tab:target_payload} reports the payload required to first reach common accuracy thresholds. At 40\% accuracy, FedPDS required mean payloads of 11.26, 12.77, and 35.35 MiB on CIFAR-10, CINIC-10, and UCI HAR. These were below PFAKD's 13.13, 16.58, and 47.63 MiB. All FedPDS runs reached 60\% on each dataset, whereas PFAKD runs did not reach this threshold within 200 rounds. Under these static protocols and selected targets, fewer training rounds offset FedPDS's additional per-round message cost.

\begin{table}[!t]
\caption{Cumulative Logical Training Payload to First Reach Target Static Test Accuracy (MiB)}
\label{tab:target_payload}
\centering
\footnotesize
\setlength{\tabcolsep}{1pt}
\renewcommand{\arraystretch}{1.12}
\begin{tabular*}{\columnwidth}{@{\extracolsep{\fill}}lccccc@{}}
\toprule
Method & \(\ge20\%\) & \(\ge40\%\) & \(\ge60\%\) & \(\ge80\%\) & Last 10 (\%) \\
\midrule
\multicolumn{6}{l}{\textbf{CIFAR-10}} \\
PFAKD & 4.15\textpm{}0.00 & 13.13\textpm{}2.39 & NR & NR & 48.07\textpm{}1.19 \\
\rowcolor{FedPDSRow}
FedPDS & 4.44\textpm{}0.00 & 11.26\textpm{}0.00 & 83.18\textpm{}2.62 & NR & 72.88\textpm{}0.15 \\
\addlinespace[2pt]
\multicolumn{6}{l}{\textbf{CINIC-10}} \\
PFAKD & 4.15\textpm{}0.00 & 16.58\textpm{}3.59 & NR & NR & 49.21\textpm{}0.86 \\
\rowcolor{FedPDSRow}
FedPDS & 4.44\textpm{}0.00 & 12.77\textpm{}2.62 & 145.26\textpm{}2.27 & NR & 65.83\textpm{}0.26 \\
\addlinespace[2pt]
\multicolumn{6}{l}{\textbf{UCI HAR}} \\
PFAKD & 9.02\textpm{}8.75 & 47.63\textpm{}1.08 & NR & NR & 53.66\textpm{}1.05 \\
\rowcolor{FedPDSRow}
FedPDS & 11.12\textpm{}9.33 & 35.35\textpm{}3.53 & 152.67\textpm{}20.52 & NR & 64.36\textpm{}2.06 \\
\bottomrule
\end{tabular*}
\par\smallskip
\parbox{\columnwidth}{For each run, the first round reaching each threshold determines cumulative payload. Values are means and sample standard deviations. NR means no run reached the threshold within 200 rounds. If only some runs reach a threshold, statistics are restricted to successful runs. Last-ten-round accuracy is reported independently. Lower payload and higher accuracy are better.}
\end{table}

We additionally measured local computation and memory through mature-state single-client replay on an NVIDIA GeForce RTX 3050 Laptop GPU. Measurements used CIFAR-10 periodic drift and compared PFAKD, backbone-only A2, and FedPDS. Clients 0, 1, and 2 were fixed. Each method restored its completed round-200 backbone, private head, optimizer, and auxiliary state, then updated on the same round-200 training view.

Each update used 500 samples, five epochs, and 20 minibatches, with 32-bit floating-point precision (FP32) and one CPU thread. After three warm-up replays, each configuration was timed ten times, restoring the same initial state before each replay. CUDA was synchronized before and after timing. Measurements included batching, host-to-GPU transfer, loss computation, backpropagation, optimizer updates, and accumulation of client statistics. They excluded state restoration, disk reads, testing, server aggregation, and network transmission.

\begin{table}[!t]
\caption{Local Computation and Auxiliary-State Cost on CIFAR-10 With Periodic Drift}
\label{tab:local_overhead}
\centering
\footnotesize
\setlength{\tabcolsep}{1pt}
\renewcommand{\arraystretch}{1.12}
\begin{tabular*}{\columnwidth}{@{\extracolsep{\fill}}p{0.39\columnwidth}ccc@{}}
\toprule
Metric & PFAKD & A2 & FedPDS \\
\midrule
Update time (ms) & 117.76\textpm{}0.55 & 247.73\textpm{}1.42 & 329.83\textpm{}4.09 \\
Relative time & 1.00\(\times\) & 2.10\(\times\) & 2.80\(\times\) \\
Peak GPU memory (MiB) & 95.59 & 95.73 & 95.73 \\
Client auxiliary tensors (KiB) & 0.31 & 20.40 & 20.40 \\
Server auxiliary tensors (KiB) & 0.09 & 32.04 & 32.04 \\
\bottomrule
\end{tabular*}
\par\smallskip
\parbox{\columnwidth}{Timing summarizes medians of ten replays per client, averaged over three clients per run, then summarized over training runs. Relative times use paired within-run, within-client ratios. Memory and state sizes are maxima over the measured configurations. Measurements use one NVIDIA GeForce RTX 3050 Laptop GPU; exclusions and tensor accounting are detailed in the text.}
\end{table}

For each client, we took the median of ten replay times, then averaged the three clients within each run. Table~\ref{tab:local_overhead} reports means and sample standard deviations across training runs. Relative times were computed as paired ratios within each run and client before the same aggregation. Memory and auxiliary-state values are maxima over measured configurations. GPU memory denotes PyTorch peak allocated tensor memory. Client auxiliary tensors exclude the model, frozen global backbone teacher, and optimizer. Server auxiliary tensors include prototypes, valid-class masks, prototype reliability weights, and previous frequency records for all 50 clients. Both include compatibility zero buffers retained by the implementation, but exclude Python containers and allocator overhead.

FedPDS required approximately 2.80 times PFAKD's local update time, while peak allocated GPU memory increased by approximately 0.14 MiB. A2 and FedPDS had identical reported auxiliary tensor sizes, but FedPDS required longer local updates. Auxiliary-state size and computational cost therefore need to be evaluated separately.

\section{Discussion}
\label{sec:discussion}

FedPDS achieved favorable personalized prediction performance under the controlled dynamic protocols on two image datasets and the UCI HAR sensor dataset. It also exceeded base PFAKD under fixed class proportions. Together, these findings support the overall design of using shared semantic prototypes to coordinate private-head adaptation and backbone representation learning within the evaluated settings.

The two supervision paths use a common semantic reference while directly targeting different parameter components. P-FGD combines fast–slow prototype fusion, geometric correction, and class reliability control to construct shared prototypes and prototype reliability weights. FHST combines current smoothed class frequencies with prototype similarities to construct FHST teacher distributions over non-target classes. Weighted square-root probability matching provides additional supervision to private heads. The backbone uses the same prototypes for discrimination, with an additional margin conditioned on current frequency changes, global-backbone prototype teacher correctness, and self-normalized feature residuals. Base cross-entropy continues to train both components jointly. Our motivating diagnostic experiments reveal two key phenomena under class-proportion drift: prediction degradation arising from shifted label distributions and altered gradient composition for the shared backbone.

The ablations support the combined contribution of backbone supervision when FHST and shared prototype construction are already enabled. Adding backbone supervision improved four-scenario average accuracy on all three datasets, although the magnitude varied across tasks. On UCI HAR, FHST alone (A1) provided limited improvement over the base configuration (A0), whereas FedPDS produced a larger improvement. This pattern supports the overall dual-path configuration in the evaluated setting.

Performance gains observed under static conditions also shape how we interpret the improvements seen in dynamic-drift scenarios. Compatibility with fixed class proportions indicates that the additional supervision can benefit personalized training without distribution drift. The gains over PFAKD may reflect both adaptation to changing class proportions and prototype-based auxiliary supervision. The dynamic margin adds only small, task-dependent gains. The A3–A1 comparison measures their combined backbone-side contribution when FHST and common prototype construction are retained. The matched replacement experiment further showed higher accuracy with P-FGD than with plain prototypes while prototype supervision remained enabled.

The overhead analysis identifies a trade-off between predictive performance, communication, and local computation. Over 200 rounds, FedPDS increased cumulative logical training payload over PFAKD by approximately 9.48\% for image tasks and 6.53\% for UCI HAR. Additional messages primarily supported prototype statistics and semantic guidance. In the CIFAR-10 GPU replay measurements, however, a local update required approximately 2.80 times PFAKD’s runtime. While FedPDS introduces only limited extra communication overhead, it incurs non-negligible additional local computation cost. Deployment assessments should consider communication, local update time, and memory use together, although this study does not measure communication latency.

The current evaluation covers two image tasks, one sensor task, and four controlled class-proportion drift scenarios. Our framework is developed under the assumptions of fixed label space and approximately stable class-conditional distributions. Future evaluations should test diverse class-proportion trajectories, changing class-conditional distributions, unseen classes, and real-world data streams to assess generalizability. Measurements on physical edge devices could clarify the computational, latency, and power requirements of deployment.

\section{Conclusion}
\label{sec:conclusion}

This paper presented FedPDS, a proportion-guided dual-path supervision framework for personalized federated classification under dynamic class-proportion shift. P-FGD combines fast–slow prototype fusion, geometric correction, and reliability control to provide shared semantic prototypes for private heads and the shared backbone. FHST combines current smoothed class frequencies with these prototypes to construct teacher distributions over non-target classes. Its additional gradients update only private heads. The same prototypes support backbone discrimination, with an additional margin modulated by currently measured frequency changes. The auxiliary losses directly update different parameter sets, while cross-entropy continues to train both components jointly.

FedPDS achieved the highest mean accuracy in 11 of 12 dynamic dataset–scenario combinations. It also outperformed PFAKD under fixed class proportions. The A3–A1 comparisons indicated that the additional benefit of backbone supervision varied across tasks. Matched CIFAR-10 comparisons further supported the contribution of the class-frequency term in the FHST teacher under the evaluated scenarios. These benefits must be considered alongside additional communication costs and application requirements.

FedPDS provides a framework that uses reliable, debiased shared semantic prototypes to address the distinct supervision needs of private heads and shared representations. Future work should isolate the contributions of individual P-FGD and FHST components and evaluate adaptation under more complex distribution shifts. Benchmarks on physical edge devices could clarify resource requirements during continual adaptation.

\appendices
\section{Additional Formulas, Implementation Details, and Supplementary Diagnostics}
\label{app:details}

\renewcommand{\thesubsection}{\thesection.\arabic{subsection}}
\renewcommand{\thesubsectiondis}{\thesubsection}
\setcounter{subsection}{0}
\renewcommand{\thefigure}{A\arabic{figure}}
\renewcommand{\thetable}{A\arabic{table}}
\setcounter{figure}{0}
\setcounter{table}{0}
\providecommand{\theHfigure}{}
\providecommand{\theHtable}{}
\renewcommand{\theHfigure}{appendix.\arabic{figure}}
\renewcommand{\theHtable}{appendix.\arabic{table}}

This appendix supplements the implementation details in Section~\ref{sec:method} and the experimental observations in Section~\ref{sec:experiments}. Sections~\ref{app:prototype_stats}--\ref{app:training_algorithm} define the statistics, normalization procedures, and complete training algorithm. Sections~\ref{app:freezing}--\ref{app:shift_decomposition} provide exploratory interventions, paired diagnostics, and a theoretical decomposition supporting the motivating observations. Section~\ref{app:static_comparison} extends the static personalization comparison. Section~\ref{app:hyperparameters} lists the default hyperparameters and current drift-signal settings. Section~\ref{app:margin_ablation} examines the additional dynamic margin while retaining base prototype supervision. Section~\ref{app:frequency_conditioning} compares the FHST teacher's class-frequency term with simple frequency-ratio bias correction.

\subsection{Class Statistics and Prototype Reliability Weights}
\label{app:prototype_stats}

Clients accumulate class statistics during the final local epoch. Let \(z_{i,n}^{t,\mathrm{last}}\) denote the feature of sample \(n\), computed before its minibatch parameter update in that epoch. The uploaded class-wise feature sums and sample counts are
\begin{equation}
\begin{aligned}
\mathbf f_{i,c}^t
&=\sum_{n:y_{i,n}^t=c}
\operatorname{norm}\!\bigl(\operatorname{sg}(z_{i,n}^{t,\mathrm{last}})\bigr),\\
n_{i,c}^t&=\sum_n\mathbf 1[y_{i,n}^t=c].
\end{aligned}
\label{eq:app_class_statistics}
\end{equation}

The server defines reliability components using class coverage, cross-client directional agreement, and the discrepancy between fast and slow prototypes:
\begin{equation}
q_{c,\mathrm{cov}}^{t+1}
=\frac{\sum_{i\in\mathcal S_t}\mathbf 1[n_{i,c}^t>0]}
{|\mathcal S_t|},
\label{eq:app_class_coverage}
\end{equation}
\begin{equation}
q_{c,\mathrm{agr}}^{t+1}
=\exp\!\left(-\frac{D_c^t}{\tau_{\mathrm{agr}}}\right),
\quad
q_{c,\mathrm{tmp}}^{t+1}
=\frac{1}{1+\gamma d_c^{t+1}}.
\label{eq:app_reliability_components}
\end{equation}
Here, \(\tau_{\mathrm{agr}}\) controls how rapidly the directional-agreement weight decays as cross-client dispersion increases. The temporal-stability coefficient \(\gamma\) controls sensitivity to directional discrepancies between fast and slow prototypes.

For a currently observed class \(c\in\mathcal O_t\), \(D_c^t\) is the client directional dispersion weighted by uploaded sample counts:
\begin{equation}
\begin{aligned}
D_c^t
={}&\frac{1}{\sum_{i\in\mathcal S_t:n_{i,c}^t>0}n_{i,c}^t}
\sum_{i\in\mathcal S_t:n_{i,c}^t>0}n_{i,c}^t\\
&\times\Bigl[1-\cos\!\bigl(
\operatorname{norm}(\mathbf f_{i,c}^t/n_{i,c}^t),
\bar p_c^t\bigr)\Bigr].
\end{aligned}
\label{eq:app_directional_dispersion}
\end{equation}
Dispersion is not computed for unobserved classes. Their prototype reliability is set to zero for the next round, while their historical prototypes are retained.

\subsection{Non-Target Normalization in FHST}
\label{app:fhst_normalization}

For \(c\in\mathcal N_t(y)\), the teacher and student class probabilities are
\begin{equation}
\begin{aligned}
P_{i,c}^{T,t}(x)
&=\frac{\exp(\ell_{i,c}^{T,t}(x)/\tau_h)}
{\sum_{k\in\mathcal N_t(y)}\exp(\ell_{i,k}^{T,t}(x)/\tau_h)},\\
P_{i,c}^{S,t}(x)
&=\frac{\exp(\ell_{i,c}^{S,t}(x)/\tau_h)}
{\sum_{k\in\mathcal N_t(y)}\exp(\ell_{i,k}^{S,t}(x)/\tau_h)}.
\end{aligned}
\label{eq:app_non_target_probabilities}
\end{equation}

Set \(a_c^t=w_c^t\). A uniform fallback, \(a_c^t=1\), is used only when prototype reliability weights are zero for all valid classes. The FHST non-target matching weights are
\begin{equation}
\begin{aligned}
\widetilde w_{i,c}^t(x)
&=\frac{|\mathcal N_t(y)|a_c^t}
{\max\!\left(\sum_{k\in\mathcal N_t(y)}a_k^t,
\varepsilon_{\mathrm{num}}\right)},\\
&\qquad c\in\mathcal N_t(y).
\end{aligned}
\label{eq:app_non_target_weights}
\end{equation}

\subsection{Current Gating and Self-Normalization in the Backbone Path}
\label{app:backbone_gating}

The current drift gate is obtained from total variation \(\delta_i^t\):
\begin{equation}
g_{i,\mathrm{raw}}^t
=\operatorname{clip}\!\left(
\frac{\delta_i^t-\delta_{\min}}
{\max(\delta_{\tau}-\delta_{\min},\varepsilon_{\mathrm{num}})},
0,1\right).
\label{eq:app_current_drift_gate}
\end{equation}

The normalized increase pressure for the ground-truth class is
\begin{equation}
\bar v_{i,y}^t
=\frac{v_{i,y}^t}
{\max\!\left(\max_c v_{i,c}^t,\varepsilon_{\mathrm{num}}\right)}.
\label{eq:app_normalized_pressure}
\end{equation}

The frozen global backbone and prototypes available at the round's beginning yield the global-backbone prototype teacher prediction:
\begin{equation}
\hat y_{\mathrm{tea}}(x)
=\arg\max_{c\in\mathcal V_t}
\cos\!\bigl(\operatorname{sg}(z_g^t(x)),p_c^t\bigr).
\label{eq:app_backbone_teacher_prediction}
\end{equation}

Within the current minibatch, detached activation strengths \(s_i^t(x)\) weight detached raw feature residuals \(e_i^t(x)\). Their weighted mean defines the self-normalization scale:
\begin{equation}
S_i^t
=\frac{\sum_x\operatorname{sg}(s_i^t(x))
\operatorname{sg}(e_i^t(x))}
{\max\!\left(\sum_x\operatorname{sg}(s_i^t(x)),
\varepsilon_{\mathrm{num}}\right)}.
\label{eq:app_residual_scale}
\end{equation}

\subsection{Complete Training Procedure}
\label{app:training_algorithm}

Algorithm~\ref{alg:fedpds} summarizes FedPDS. States indexed by \(t\) are available at round start. Private heads, optimizer states, and fast and slow prototypes persist across rounds. Current drift gates and pressures are recomputed without historical accumulation and are zero when previous frequency records are unavailable. A zero gate removes only the additional margin. Updated prototypes are used from the next round.

\makeatletter
\@ifundefined{c@fedpdsalgorithm}{\newcounter{fedpdsalgorithm}}{}
\makeatother
\setcounter{fedpdsalgorithm}{0}
\refstepcounter{fedpdsalgorithm}
\label{alg:fedpds}
\par\medskip
\noindent\textbf{Algorithm~\arabic{fedpdsalgorithm}.} FedPDS training.
\par\smallskip\hrule\smallskip
\begin{algorithmic}[1]
\STATE \textbf{Input:} Training views \(\{\mathcal D_i^t\}\), participation schedule \(\{\mathcal S_t\}\), rounds \(T\), local epochs \(E\), and learning rate \(\eta\).
\STATE \textbf{Initialize:} \(\theta_g^1\), private heads \(\{\phi_i\}\), and optimizers; \(\mathcal V_1=\varnothing\); prototype states and frequency records unavailable.
\FOR{\(t=1,\ldots,T\)}
  \STATE Send \(\theta_g^t\), \((p_c^t,w_c^t,\mathcal V_t)\), and \(\tilde\pi_i^{\mathrm{prev}}\) to clients \(i\in\mathcal S_t\).
  \FORALL{\(i\in\mathcal S_t\)}
    \STATE Set \(\theta_i\leftarrow\theta_g^t\); use the frozen global backbone teacher.
    \STATE Estimate \(\tilde\pi_i^t\) by~\eqref{eq:smoothed_frequency}; compute \(g_{i,\mathrm{raw}}^t\) and \(v_{i,c}^t\) by~\eqref{eq:app_current_drift_gate} and~\eqref{eq:class_increase_pressure}.
    \STATE Reset \((\mathbf f_{i,c}^t,n_{i,c}^t)\) to zero.
    \FOR{each minibatch in \(\mathcal D_i^t\), over \(E\) local epochs}
      \STATE Compute \(\mathcal L_{\mathrm{CE}}\), \(\mathcal L_{\mathrm{FD}}\), \(\mathcal L_{\mathrm{FHST}}\), and \(\mathcal L_{\mathrm P}\) using Section~\ref{sec:method}.
      \STATE In the final epoch, accumulate detached, normalized features by~\eqref{eq:app_class_statistics} before the update.
      \STATE Update \((\theta_i,\phi_i)\) by SGD with~\eqref{eq:joint_objective}.
    \ENDFOR
    \STATE Upload \(\theta_i\), \((\mathbf f_{i,c}^t,n_{i,c}^t)\), and \(\tilde\pi_i^t\).
  \ENDFOR
  \STATE Aggregate \(\theta_g^{t+1}=|\mathcal S_t|^{-1}\sum_{i\in\mathcal S_t}\theta_i\).
  \STATE Update \((p_c^{t+1},w_c^{t+1},\mathcal V_{t+1})\) through P-FGD; normalize and replace participating clients' frequency records.
  \STATE Broadcast \(\theta_g^{t+1}\); evaluate private-head predictions without adaptation, following Section~\ref{subsec:experimental_setup}.
\ENDFOR
\STATE \textbf{Output:} \(\theta_g^{T+1}\), private heads \(\{\phi_i\}\), and round-wise personalized test accuracy.
\end{algorithmic}
\par\smallskip\hrule\medskip

Loss eligibility, stop-gradient operations, and fallback rules follow Section~\ref{sec:method}. Hyperparameters and evaluation settings follow Section~\ref{subsec:experimental_setup} and Table~\ref{tab:hyperparameters}.

\subsection{Exploratory Parameter-Freezing Intervention}
\label{app:freezing}

\begin{figure}[!t]
\centering
\includegraphics[width=\columnwidth]{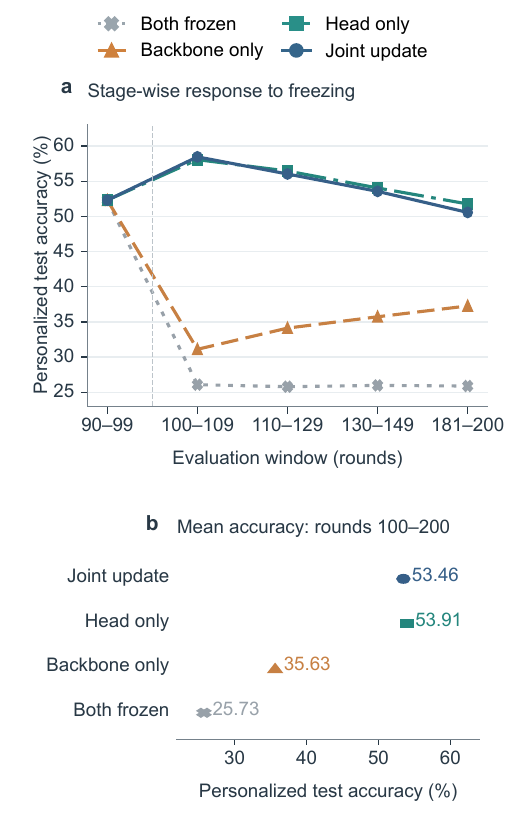}
\caption{Exploratory parameter-freezing intervention on CIFAR-10. (a) Personalized accuracy across five evaluation windows. These discrete windows have unequal durations; connecting lines guide the eye and do not represent per-round trajectories or interpolation. The vertical dashed line separates the pre-intervention window from windows starting at round 100. (b) Mean personalized test accuracy over rounds 100--200, shown independently of the stage axis. Results use CIFAR-10 validation; accuracy is reported in percent.}
\label{fig:app_freezing}
\end{figure}

We conducted an exploratory validation intervention on CIFAR-10 under the Synchronized Abrupt-100 scenario to examine responses in different parameter subspaces. All four groups trained base PFAKD normally for the first 99 rounds. From round 100, they froze both components, updated only the private head, updated only the shared backbone, or continued joint updates. Fig.~\ref{fig:app_freezing} summarizes its results.

Freezing both components substantially reduced post-shift accuracy. Updating only the head yielded \(53.91\%\) over rounds 100--200, exceeding backbone-only updates at \(35.63\%\) and slightly exceeding joint updates at \(53.46\%\). This exploratory observation indicates that continued head updates mitigated post-shift prediction degradation in this setting.

\subsection{Paired Frequency-Ratio Correction and Backbone Classification-Gradient Diagnostics}
\label{app:frequency_gradient}

We examined how old model outputs responded to changes in evaluation class proportions. Separately, we measured how changing class weights affected backbone classification gradients at fixed model parameters. Experiments used CIFAR-10 Validation, base PFAKD-A0, 50 clients, 10 participants per round, and five local epochs. Read-only probes ran before local updates, and runs ended at round 100 as planned. Each readout was averaged over the ten participating clients within a run, then summarized across training runs.

\begin{figure}[!t]
\centering
\includegraphics[width=\columnwidth]{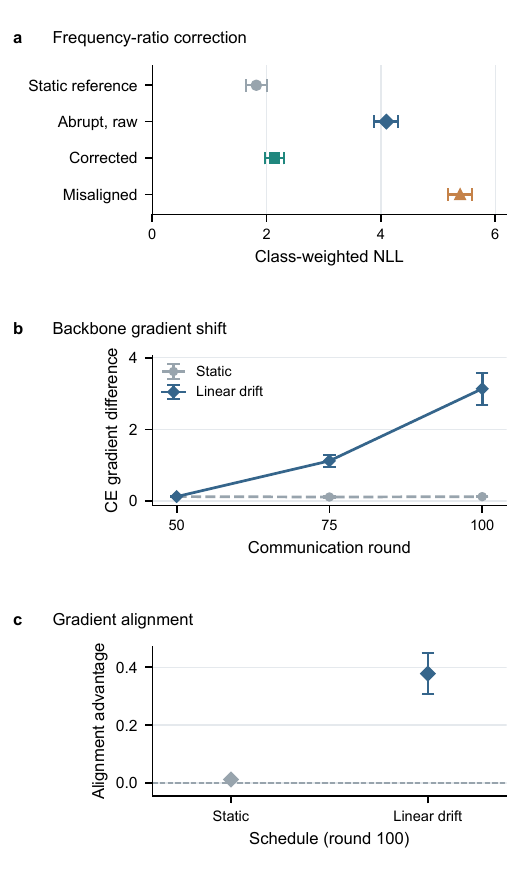}
\caption{Exploratory frequency-ratio correction and backbone classification-gradient diagnostics. (a) Absolute NLL under four conditions at round 100. Gray circles show the static reference, blue diamonds the raw abrupt-shift condition, green squares frequency-ratio correction (Corrected), and orange triangles class-misaligned correction (Misaligned). Points and horizontal error bars show means and sample SDs across training runs after averaging clients within each run. (b) Norm of the difference between backbone CE gradients mixed using current and initial class proportions, at rounds 50, 75, and 100. Lines and error bars show means and sample SDs across training runs. (c) Round-100 cosine-alignment advantage of independent current-training gradients toward the current-proportion mixture over the initial-proportion mixture. Positive values favor the current mixture. Diamonds and error bars show means and sample SDs across training runs. Each readout first averages ten clients per run. All probes use CIFAR-10 Validation and PFAKD-A0. Independent training samples share no source images with the balanced gradient probe. Error bars represent sample SDs across training runs, not confidence intervals.}
\label{fig:app_frequency_gradient}
\end{figure}

At round 100, the frequency-ratio correction probe paired synchronized-shift and static groups client by client. All 30 pairs had identical pre-update model-state fingerprints and balanced Validation source-image fingerprints. The shifted group retained raw predictions, frequency-ratio-corrected predictions, and a negative control with the correction shifted by one class. The correction added the log ratio of current to previous-participation smoothed frequencies. Validation labels were not used to estimate class proportions. NLL was obtained by class-conditional reweighting of balanced Validation samples. Fig.~\ref{fig:app_frequency_gradient}(a) summarizes absolute NLL across four conditions.

Mean NLL in the raw shifted group was 4.096. Frequency-ratio correction reduced it to 2.135, still above the static reference of 1.821. Class-misaligned correction increased NLL to 5.386. Frequency-ratio correction reduced NLL for all 30 clients; misaligned correction increased it above raw predictions for 27 clients. This paired intervention indicates that class-proportion changes explained part of the prediction degradation in this setting. Correction did not fully recover the static reference.

At rounds 50, 75, and 100, the backbone probe held each model at its current parameter state. It combined the same class-conditional CE gradients using either current or initial class proportions. Gradient-difference norms under linear shift were 0.121, 1.119, and 3.136, compared with 0.121, 0.109, and 0.119 under static conditions (Fig.~\ref{fig:app_frequency_gradient}(b)). At round 100, independent current-training gradients had alignment advantages of 0.378 under linear shift and 0.012 under static conditions (Fig.~\ref{fig:app_frequency_gradient}(c)). These independent samples shared no source images with the balanced probe, providing an additional readout for comparing the two gradient mixtures. Static and linear groups had identical client model states and probe sources only at round 50; subsequent training histories differed.

The two diagnostics showed partial recovery of old predictions through frequency-ratio correction and changes in backbone CE gradients with class-mixture weights. They supplement the two motivating observations. Formal Test comparisons and ablations in Section~\ref{sec:experiments} evaluate method performance and component contributions.

\subsection{Theoretical Decomposition of Class-Proportion Changes}
\label{app:shift_decomposition}

Assume stable class-conditional distributions and positive relevant densities and class proportions. For any classes \(c\) and \(k\), the log ratio of their input-conditioned class probabilities satisfies
\begin{equation}
\begin{aligned}
\log\frac{P_i^t(y=c\mid x)}{P_i^t(y=k\mid x)}
={}&\log\frac{P_i(x\mid y=c)}{P_i(x\mid y=k)}\\
&+\log\frac{\pi_{i,c}^t}{\pi_{i,k}^t}.
\end{aligned}
\label{eq:app_conditional_probability_decomposition}
\end{equation}
Even with unchanged class-conditional distributions, changes in relative class frequencies alter the ratio of input-conditioned class probabilities. Class-proportion changes can therefore cause old predictions to mismatch the current distribution.

At fixed model parameters in round \(t\), let \(g_{i,c}^t\) denote client \(i\)'s conditional expected gradient for class \(c\). The local expected gradient decomposes as
\begin{equation}
g_i^t=\sum_{c=1}^{C}\pi_{i,c}^t g_{i,c}^t.
\label{eq:app_gradient_decomposition}
\end{equation}
FedPDS uniformly aggregates shared-backbone parameters across clients in \(\mathcal S_t\). Under a first-order approximation at a common parameter state, the aggregated update corresponds to the uniform average of participating clients' local expected gradients. Changes in class proportions or the participating-client composition can therefore alter class contributions to shared-backbone updates, even with equal client aggregation weights. The magnitude of the resulting change still depends on the directions and magnitudes of class-conditional gradients.

\subsection{Extended Comparison of Static Personalized Performance}
\label{app:static_comparison}

\begin{figure}[!t]
\centering
\includegraphics[width=\columnwidth]{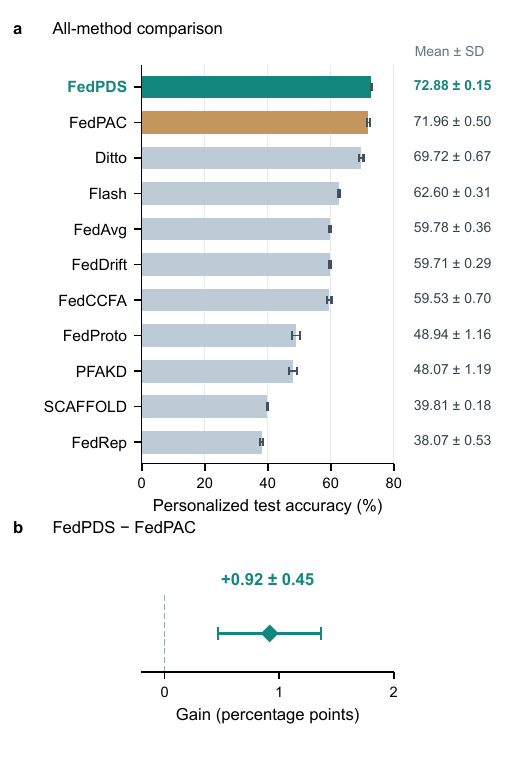}
\caption{Personalized test performance under fixed class proportions on CIFAR-10. (a) All 50 clients are evaluated each round using 200 local Test samples drawn under their respective fixed class proportions. Accuracies are sample-weighted within each round and then averaged over rounds 191--200. Bars show mean accuracy across training runs; error bars show one sample SD in either direction. Methods are sorted by mean accuracy. Teal denotes FedPDS; brown denotes FedPAC, the external baseline with the highest evaluated mean. (b) Within-run accuracy differences between FedPDS and FedPAC, in percentage points. The diamond and error bar show the mean and sample SD of paired differences across training runs. The dashed line marks zero. Training runs, rather than clients or communication rounds, are the replication units. No significance test is performed.}
\label{fig:app_static_comparison}
\end{figure}

We further compared FedPDS with nine external baselines and base PFAKD under CIFAR-10's fixed class-proportion protocol. Experiments used 50 clients, 10 participants per round, 200 communication rounds and five local epochs per participation. Methods shared client partitions, participation schedules, and evaluation procedures, while retaining their own parameter-sharing schemes and additional local training stages. PFAKD and FedPDS reused the main-text static runs; the other nine baselines were additionally run under the same protocol. Fig.~\ref{fig:app_static_comparison} summarizes all 11 methods.

FedPDS achieved \(72.88\pm0.15\%\) over the final ten rounds, the highest mean among the evaluated methods. FedPAC and Ditto reached \(71.96\pm0.50\%\) and \(69.72\pm0.67\%\), respectively. Their mean gaps from FedPDS were 0.92 and 3.15 percentage points. FedPDS exceeded base PFAKD's \(48.07\pm1.19\%\) by 24.80 percentage points. This comparison extends the main-text static compatibility evaluation beyond the base method. It shows favorable late-stage mean personalized accuracy under this stable CIFAR-10 class-proportion setting.

Fig.~\ref{fig:app_static_comparison}(b) gives paired comparisons against FedPAC, the strongest evaluated external baseline by mean accuracy. The paired mean difference was \(+0.92\pm0.45\) percentage points.

The supplementary static comparison on UCI HAR shows that FedPDS does not outperform Ditto on every task. Using all 30 users' complete local Test pools and the main-text final-ten-round metric, FedAvg, Ditto, and FedPDS achieved \(64.06\pm0.73\%\), \(64.47\pm1.30\%\), and \(64.36\pm2.06\%\), respectively. FedPDS exceeded base PFAKD's \(53.66\pm1.05\%\), but its mean difference from Ditto was \(-0.11\) percentage points. The paired differences were not consistently positive across runs.

\subsection{Default Hyperparameters and Current Drift-Signal Settings}
\label{app:hyperparameters}

Table~\ref{tab:hyperparameters} lists the default method hyperparameters, consistent with saved configurations from the completed FedPDS runs. The same method hyperparameters were used across all three datasets. Client counts, participation rates, batch sizes, and round-wise sampling budgets are specified in the experimental setup.

\begin{table}[!t]
\caption{Default Method Hyperparameters of FedPDS}
\label{tab:hyperparameters}
\centering
\footnotesize
\setlength{\tabcolsep}{2pt}
\renewcommand{\arraystretch}{1.12}
\begin{tabular*}{\columnwidth}{@{\extracolsep{\fill}}p{0.47\columnwidth}cc@{}}
\toprule
Parameter & Symbol & Default \\
\midrule
FD, FHST, and backbone-loss weights & \(\lambda_B,\lambda_F,\lambda_S\) & 0.5, 1, 1 \\
Prototype similarity temperature & \(\tau_p\) & 0.2 \\
FHST distillation temperature & \(\tau_h\) & 1 \\
Fast and slow prototype EMA coefficients & \(\mu_F,\mu_S\) & 0.5, 0.95 \\
Fast--slow discrepancy scale & \(\tau_{\mathrm{tr}}\) & 0.1 \\
Geometric-correction warm-up rounds & \(T_w\) & 15 \\
Maximum geometric-correction mixing & \(\alpha_{\max}\) & 1 \\
Temporal-stability coefficient & \(\gamma\) & 2 \\
Cross-client agreement scale & \(\tau_{\mathrm{agr}}\) & 0.1 \\
Prototype reliability exponent & \(\rho\) & 1 \\
Additive class-frequency smoothing & \(a\) & 1 \\
Class-rarity weight cap & Cap on \(\chi\) & 3 \\
Drift-gate lower and saturation thresholds & \(\delta_{\min},\delta_{\tau}\) & 0.02, 0.1 \\
Class-increase pressure cap & \(v_{\max}\) & 2 \\
Dynamic-margin coefficient & \(\beta\) & 0.25 \\
Normalized-pressure threshold & \(\zeta\) & 0.5 \\
Self-normalized residual cap & \(R\) & 2 \\
Class-frequency logarithm floor & \(\varepsilon_{\pi}\) & \(10^{-6}\) \\
Square-root and normalization floor & \(\varepsilon_{\mathrm{num}}\) & \(10^{-12}\) \\
Weighted prototype-loss denominator floor & \(\varepsilon_{\omega}\) & \(10^{-6}\) \\
\bottomrule
\end{tabular*}
\end{table}

\subsection{Dynamic-Margin Ablation With Prototype Supervision Retained}
\label{app:margin_ablation}

We compared P0 and P1 (FedPDS) to distinguish base prototype discrimination from the additional dynamic margin. Both retained identical cross-entropy, base feature distillation, FHST, P-FGD prototype construction, and reliability--rarity-weighted prototype supervision. P0 set \(\beta=0\) in~\eqref{eq:dynamic_margin}, removing the additional ground-truth prototype-logit margin. Base prototype cross-entropy in~\eqref{eq:prototype_loss} still trained the backbone.

FedPDS used \(\beta=0.25\). Its margin combined the current drift gate, class-increase pressure, prototype reliability, global-backbone prototype teacher correctness, and the current self-normalized feature residual. The margin was subtracted from the ground-truth logit as in~\eqref{eq:margin_adjusted_logits}, without historical pressure or gating. P1 denotes the same FedPDS configuration labeled A3 in the dual-path ablation. Thus, P1--P0 measures the main-window accuracy change from adding the current-drift-conditioned margin while retaining other supervision. It does not measure the benefit of enabling the entire backbone path.

This comparison includes P0/P1 runs across three datasets and four shift scenarios. Each run used 200 rounds and five local epochs per participation. Client counts, participation rates, sampling budgets, and evaluation timing followed the main experimental setup. Within each run, both configurations used identical initial models, data protocols, and participation schedules.

Participating clients' round-wise personalized test accuracies were sample-weighted within each round. Main windows were rounds 51--200 for Linear, Abrupt, and Periodic, and rounds 100--200 for Sync. We first averaged the four scenario results equally within each run, then reported the mean and sample SD across training runs.

\begin{table}[!t]
\caption{Dynamic-Margin Ablation With Base Prototype Supervision Retained: Four-Scenario Averages}
\label{tab:margin_ablation}
\centering
\footnotesize
\setlength{\tabcolsep}{1pt}
\renewcommand{\arraystretch}{1.12}
\begin{tabular*}{\columnwidth}{@{\extracolsep{\fill}}lccc@{}}
\toprule
Dataset & P0 (\%) & \shortstack{P1 (FedPDS)\\(\%)} & \(\Delta\) (pp) \\
\midrule
CIFAR-10 & \(71.17\pm0.28\) & \(\mathbf{71.26\pm0.29}\) & \(+0.085\pm0.012\) \\
CINIC-10 & \(62.81\pm0.65\) & \(\mathbf{62.81\pm0.65}\) & \(+0.001\pm0.021\) \\
UCI HAR & \(85.94\pm0.50\) & \(\mathbf{86.01\pm0.47}\) & \(+0.064\pm0.030\) \\
\bottomrule
\end{tabular*}
\par\smallskip
\parbox{\columnwidth}{P0 omits the additional margin; P1 uses the current-drift-conditioned margin. Both retain base prototype supervision. Within-run four-scenario averages are summarized as run-wise means and sample SDs. Accuracies use two decimal places. Bold indicates the higher unrounded mean within a row. \(\Delta\) is the mean and sample SD of paired P1--P0 differences, in percentage points to three decimal places. Positive values favor FedPDS.}
\end{table}

On CIFAR-10, four-scenario average accuracies were \(71.17\pm0.28\%\) for P0 and \(71.26\pm0.29\%\) for FedPDS. The paired difference was \(+0.085\pm0.012\) percentage points. Corresponding UCI HAR values were \(85.94\pm0.50\%\) and \(86.01\pm0.47\%\), with a paired difference of \(+0.064\pm0.030\) percentage points. On CINIC-10, both means rounded to \(62.81\%\). Its paired difference was only \(+0.001\pm0.021\) percentage points, indicating a near-zero overall change. With base prototype supervision retained, the additional current-drift-conditioned margin therefore provided small, task-dependent gains in four-scenario average accuracy.

\subsection{FHST Teacher Class-Frequency Conditioning and Simple Frequency-Ratio Bias Correction}
\label{app:frequency_conditioning}

We conducted matched comparisons across CIFAR-10's four dynamic scenarios to examine the class-frequency term in the FHST teacher. NoTeacherFrequency removed only the current smoothed log-frequency term from the FHST teacher logits. All other FHST settings, P-FGD construction, and backbone supervision were retained.

A2 disabled FHST while retaining backbone prototype supervision. We denote simple frequency-ratio bias adjustment as class-proportion correction (PC). A2+PC applied PC to A2. PFAKD+PC applied the same correction to base PFAKD as a lightweight reference. Before local training, PC added the log ratio of current to previous-participation smoothed frequencies to the private head's final-layer bias. It skipped clients' first participations and was not reapplied during testing.

All configurations trained from round 1 using 50 clients, 10 participants per round, 200 communication rounds and five local epochs. Matched runs shared data protocols and participation schedules within each scenario and run. FedPDS and A2 reused existing matched runs; the remaining configurations used the same matched protocol. Round-wise personalized test accuracy was sample-weighted over participating clients. Main windows were rounds 51--200 for Linear, Abrupt, and Periodic, and rounds 100--200 for Sync.

\begin{figure}[!t]
\centering
\includegraphics[width=\columnwidth]{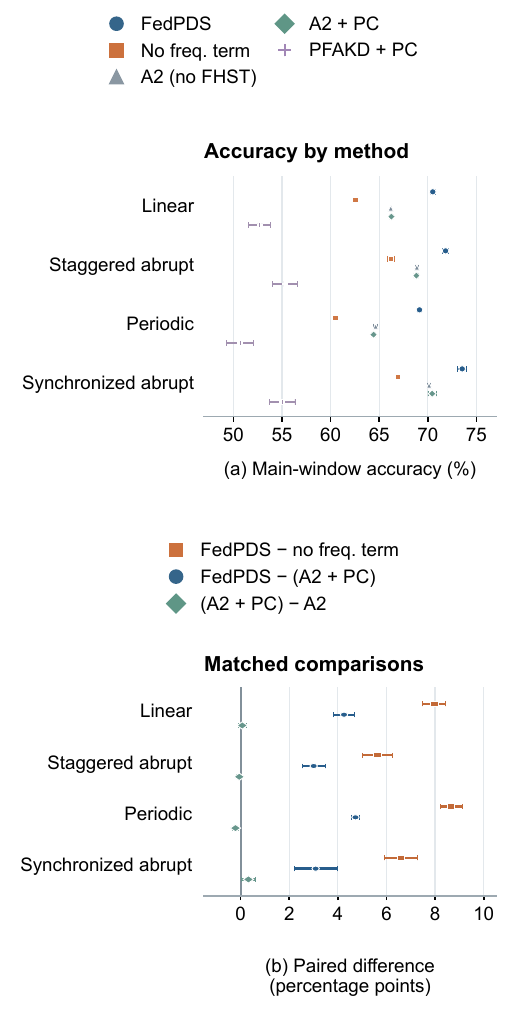}
\caption{FHST teacher class-frequency conditioning and simple frequency-ratio bias correction under dynamic CIFAR-10 scenarios. ``No freq. term'' denotes NoTeacherFrequency. (a) Main-window accuracy by method. (b) Within-run paired method differences; positive values favor the first method. Points and error bars show means and sample SDs across training runs. PC denotes class-proportion correction, the frequency-ratio bias adjustment applied before local training.}
\label{fig:frequency_conditioning}
\end{figure}

\begin{table}[!t]
\caption{Main-Window Accuracy (\%) Across Four Dynamic CIFAR-10 Scenarios}
\label{tab:frequency_conditioning}
\centering
\footnotesize
\setlength{\tabcolsep}{1pt}
\renewcommand{\arraystretch}{1.12}
\begin{tabular*}{\columnwidth}{@{\extracolsep{\fill}}lccccc@{}}
\toprule
Scenario & FedPDS & \shortstack{No freq.\\term} & A2 & A2+PC & \shortstack{PFAKD\\+PC} \\
\midrule
Linear & \(70.51\pm0.27\) & \(62.55\pm0.21\) & \(66.19\pm0.07\) & \(66.26\pm0.16\) & \(52.72\pm1.15\) \\
Abrupt & \(71.83\pm0.27\) & \(66.20\pm0.33\) & \(68.88\pm0.17\) & \(68.82\pm0.24\) & \(55.30\pm1.28\) \\
Periodic & \(69.15\pm0.19\) & \(60.48\pm0.26\) & \(64.64\pm0.18\) & \(64.42\pm0.18\) & \(50.71\pm1.37\) \\
Sync & \(73.54\pm0.46\) & \(66.94\pm0.23\) & \(70.13\pm0.15\) & \(70.45\pm0.43\) & \(55.01\pm1.33\) \\
\bottomrule
\end{tabular*}
\par\smallskip
\parbox{\columnwidth}{Values are means and sample SDs across training runs. ``No freq. term'' denotes NoTeacherFrequency. Evaluation windows match Fig.~\ref{fig:frequency_conditioning}. Training runs are the replication units; rounds and scenarios are not additional independent replicates.}
\end{table}

Relative to NoTeacherFrequency, FedPDS improved paired accuracy by \(7.97\pm0.48\), \(5.63\pm0.60\), \(8.66\pm0.45\), and \(6.60\pm0.68\) percentage points across Linear, Abrupt, Periodic, and Sync. These results support the contribution of the class-frequency term to FHST performance under this protocol. NoTeacherFrequency averaged \(64.04\pm0.24\%\) across the four scenarios, below A2's \(67.46\pm0.09\%\). Their paired difference was \(-3.42\pm0.23\) percentage points. Thus, FHST without teacher class-frequency conditioning did not outperform disabling FHST in this experiment.

With the same backbone supervision, FedPDS exceeded A2+PC by paired differences of \(4.25\pm0.43\), \(3.01\pm0.47\), \(4.72\pm0.16\), and \(3.09\pm0.88\) percentage points. A2+PC minus A2 yielded \(+0.07\pm0.16\), \(-0.06\pm0.10\), \(-0.21\pm0.14\), and \(+0.32\pm0.30\) percentage points, respectively. The direction of improvement therefore varied across scenarios.


\end{document}